\documentclass[letterpaper, 10 pt, conference]{ieeeconf}  

\IEEEoverridecommandlockouts                              

\usepackage{amsmath}  
\usepackage{amssymb}  
\usepackage{graphicx} 
\usepackage{booktabs} 
\usepackage{subcaption} 
\usepackage{url}
\graphicspath{{figures/}} 
\usepackage{balance} 
\usepackage{cite} 
\usepackage[hidelinks,breaklinks]{hyperref} 

\title{\LARGE \bf
Traffic Light Detection using Ensemble Learning by Boosting\\with Color-Based Data Augmentation
}

\author{Huei-Yung Lin$^{1}$ and Yong-Ci Chen$^{2}$
\thanks{$^{1}$Huei-Yung Lin is with the Department of Computer Science and Information Engineering,
        National Taipei University of Technology, Taipei 106344, Taiwan}%
\thanks{$^{2}$Yong-Ci Chen is with the Department of Electrical Engineering,
        National Chung Cheng University, Chiayi 621301, Taiwan}%
}

\begin{document}

\maketitle
\thispagestyle{empty}
\pagestyle{empty}

\begin{abstract}
Recent advancements in deep neural networks have significantly improved the detection and recognition of traffic lights for advanced driver assistance systems (ADAS). Traditional methods often rely on identifying traffic light boxes and then recognizing individual signal lights, which can be problematic due to variations in bulb arrangements across different regions. To address this limitation, we propose a novel traffic light detection method that directly recognizes individual signal lights. Our two-stage approach combines data augmentation and ensemble learning to achieve high detection rates. By learning color characteristics from validation sets, we can effectively identify signal light candidates with a 97.26\% accuracy rate. Subsequent classification results in a recognition accuracy of 98.6\%, surpassing the performance of existing state-of-the-art traffic light detection algorithms. Code and dataset are available at \url{https://github.com/981124/yolov7_traffic_light_detect}.
\end{abstract}

\section{INTRODUCTION}

In Taiwan, according to the Ministry of Transportation and Communications, approximately 360,000 traffic accidents occurred in 2022. Of these, a staggering 1,794 fatalities were attributed to motorcycle accidents, 160 to passenger car accidents, and 1,292 to intersection collisions. A subsequent investigation by the National Police Agency revealed that human distraction was a contributing factor in over 70\% of these incidents. To enhance road safety, many vehicles are now equipped with advanced driver assistance systems (ADAS) \cite{ma2023collision}. These systems utilize sensors like cameras, LiDAR, and radar to detect and recognize objects, enabling environmental perception. By providing alerts about potentially hazardous road conditions, ADAS can help drivers remain vigilant and reduce the risk of accidents.

As the development of self-driving cars accelerates, researchers and vehicle manufacturers are increasingly focused on achieving full autonomy \cite{liufu2021multiobjective}. According to the SAE International and NHTSA, Level 5 automation requires vehicles to operate independently in all driving scenarios without human intervention.
To attain this ambitious goal, understanding traffic infrastructure and adhering to regulations is paramount. Traffic light detection and recognition, a longstanding research area for both ADAS and self-driving systems, is a crucial component of ensuring safe and compliant autonomous driving \cite{borrego2020resource,gautam2023image}.

Early traffic light detection and recognition systems primarily relied on computer vision \cite{megalingam2023indian} and machine learning \cite{balasubramani2024fuzzy} techniques.
These systems analyzed image features like shape, color, brightness, and common location to identify and classify signal lights \cite{jensen2016vision}.
However, outdoor environments pose significant challenges due to factors like varying illumination, weather conditions, and occlusions \cite{yeh2021traffic}. Additionally, the diversity of traffic scenes further complicates algorithm development. In recent decades, deep neural networks have revolutionized traffic scene analysis. One-stage (e.g., YOLOv7 \cite{wang2022yolov7}) and two-stage (e.g., Faster R-CNN \cite{ren2015faster}) object detection networks, trained on extensive datasets, have significantly enhanced the accuracy of traffic light detection and recognition.

A common limitation of existing traffic light detection algorithms is their reliance on identifying traffic light boxes, and a coarse-to-fine framework is commonly adopted \cite{yao2024coarse}. While many datasets, particularly those from the US, feature vertically arranged traffic light boxes, horizontal arrangements and irregular patterns are prevalent in other regions \cite{chen2024traffic}.
This dependence on traffic light boxes necessitates the use of diverse datasets for global deployment. To address this issue, our approach focuses on directly detecting and classifying individual signal lights. As previous research has demonstrated \cite{lin2021two}, this method can be challenging due to small object sizes and variations in signal light colors. To overcome these limitations, we propose an ensemble learning framework incorporating recursive data augmentation based on the statistical properties of individual signal lights. By generating new training samples from difficult traffic light instances, our networks can learn to recognize a wider variety of signal lights in novel environments.

To evaluate the effectiveness of our proposed approach,
we conducted experiments using several public and private datasets. Our new traffic light detection framework was successfully validated in real-world scenarios. The key contributions of this research include:
\begin{itemize}
\item A novel network architecture for traffic light detection based on individual signal bulb classification.
\item A data augmentation method that generates challenging training samples using statistical properties.
\item An ensemble learning framework incorporating recursive data augmentation for improved performance.
\end{itemize}

\begin{figure*}[t]
  \centering
  \includegraphics[width=\textwidth]{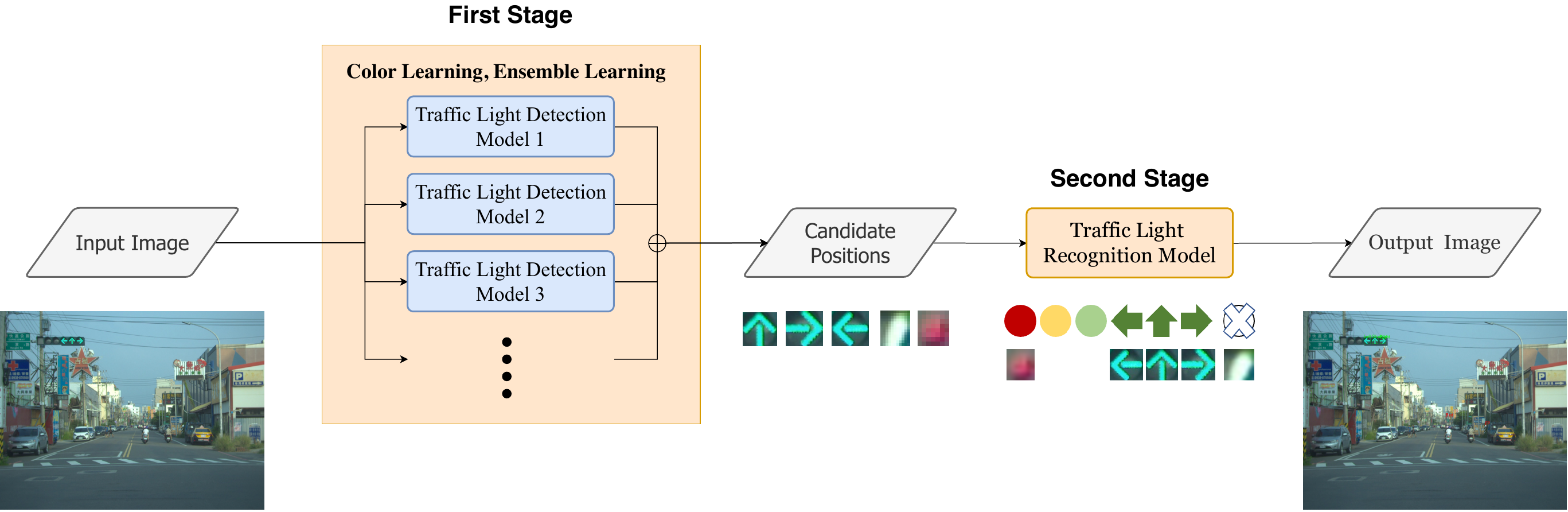}
  \caption{The system flowchart of our proposed traffic light detection and recognition approach, which leverages data augmentation and ensemble learning. In the first stage, a color learning technique is used to expand the training datasets with more challenging sample images. In the second stage, detected traffic light candidates are passed to a classification network to determine the status of traffic signals.}
  \label{fig:pipline}
\end{figure*}

\section{RELATED WORKS}

Traffic light detection is a specialized form of object detection that focuses on recognizing specific signal light patterns.
Research in this area can be categorized into fundamental object detection frameworks, methods for detecting circular lights, and techniques for recognizing arrow traffic signals.

\subsection{Object Detection}

Since AlexNet outperformed other image classification techniques in the 2012 competition, an upsurge in deep learning was started \cite{krizhevsky2017imagenet}.
Deep neural networks were then applied to object detection tasks, and achieved some successful results gradually.
Currently, the current object detection algorithms can be divided into two categories: one-stage techniques and two-stage approach.
In the literature, early network architectures were mainly based on the two-stage detection methods.
Girshick {\it et al.} proposed R-CNN \cite{girshick2014rich}, which considered object detection as a classification problem.
It extracted candidate areas from the input image, and performed feature classification for the regions.
Since the whole process was repeated for each candidate, the computational costs were very high.
Fast R-CNN extracted features and mapped the candidate areas to the feature maps to save processing time \cite{girshick2015fast}.
In a following work \cite{ren2015faster}, Faster R-CNN utilized a region proposal network (RPN) to replace the previous selective search (SS).
This was able to successfully speed up the candidate region extraction while improve the detection accuracy.

The two-stage detection networks separate object location detection and classification, and results in lower computation speed.
In one-stage algorithms, object detection is considered as a regression problem, and the image is divided into several grids.
If the center of the object falls in a certain grid, the grid will be responsible for the detection of objects and predicting the location and category.
Although the one-stage detection networks are faster, the accuracy is generally lower than the two-stage approaches.
Some of the representative techniques are the YOLO series \cite{redmon2016you, redmon2017yolo9000,Jocher_YOLOv5_by_Ultralytics_2020,wang2022yolov7} and
Single-Shot Detection (SSD) \cite{liu2016ssd}.

More recent advances in object detection techniques have integrated transformer architectures in the network pipelines.
Initially introduced for natural language processing task \cite{vaswani2017attention}, transformers have shown their potentials in computer vision, particularly in object detection \cite{han2022survey}.
Carion {\it et al.}  introduced DETR, a transformer-based architecture that reimagines object detection as a set prediction problem \cite{carion2020end}.
Unlike traditional anchor-based methods, DETR directly predicts object bounding boxes and class labels. By employing a transformer architecture, DETR avoids the use of hand-designed components such as anchor boxes and non-maximum suppression.
Swin Transformer proposed by Liu {\it et al.} \cite{liu2022video} introduced a hierarchical transformer architecture for object detection.
By capturing the information at different scales with hierarchical transformer blocks, the computational complexity and memory consumption are reduced using shifted windows.

\subsection{Circular Traffic Light Detection}

Early traffic light detection methods primarily relied on computer vision techniques \cite{omachi2010detection, gomez2014traffic}. These approaches involved converting input images to various color spaces (e.g., grayscale, HSV, YCbCr, LUV) and extracting features like brightness, color, and shape to locate traffic lights. While these methods were simple and efficient, their performance was significantly affected by external factors such as weather and lighting conditions. Machine learning algorithms were also explored in early traffic light detection research. Techniques like sliding window scanning, histogram of oriented gradients (HOG), and local binary patterns (LBP) were used to generate features, followed by support vector machine (SVM) for training and detection \cite{john2014traffic,ozcelik2017vision}.

Deep neural networks have become increasingly prevalent in traffic light detection due to advancements in deep learning.
Weber et al. proposed DeepTLR \cite{weber2016deeptlr}, a deep convolutional network based on Overfeat \cite{sermanet2013overfeat} and AlexNet, for traffic light classification. This approach generated a probability map for each class within the input image. Jensen et al. \cite{jensen2017evaluating} employed the YOLO architecture, trained on public LARA and LISA datasets, and incorporated random parameters for multi-scale training to enhance AUC. M\"uller et al. \cite{muller2018detecting} introduced TL-SSD, a modification of the SSD architecture using Inception-v3 for feature extraction \cite{szegedy2016rethinking}. They adjusted stride, prior boxes, and combined shallow and deep features to detect smaller traffic lights. Aneesh et al. \cite{aneesh2019real} utilized RetinaNet with ResNet50 for traffic light recognition, modifying anchor box sizes to accommodate smaller objects and training on Bosch datasets. More recently, Ou et al. \cite{ou2022traffic} employed ResNet for feature extraction and transformers for traffic light recognition.

\subsection{Arrow Traffic Signal Detection}

While arrow signal bulbs are essential components of traffic lights in many areas,
their detection and recognition have been overlooked in most algorithms. Cai et al. \cite{cai2012real} proposed an arrow traffic light detection method involving segmentation in YCbCr color space, followed by Gabor wavelet transform and binary 2D independent component analysis (2DICA) to extract arrow characteristics. Stephen et al. \cite{widyantoro2017circle} further employed machine learning techniques, utilizing HOG features for arrow traffic light recognition and comparing the performance of SVM, artificial neural networks, and random forest models on the VIVA dataset. Chen et al. \cite{chen2016accurate} defined arrow candidate regions in HSV color space and used the PCANet classifier to determine arrow states. Multiple object tracking (MOT) was then integrated to enhance detection accuracy and stability.

Building upon DeepTLR \cite{weber2016deeptlr}, Weber et al. \cite{weber2018hdtlr} introduced HDTLR, a two-stage approach for arrow traffic light recognition involving color recognition followed by shape classification. Kim et al. \cite{kim2018deep} also adopted a two-stage strategy, using SSD for initial detection and filtering out false positives in the second stage. Wang et al. \cite{wang2023lightweight} integrated shuffle attention into MobileNetV3-Large and replaced the network backbone with YOLOv5s to enhance small object detection. TWSVM (twin support vector machine classifier) was employed to identify color and shape in HSV color space. This approach significantly reduced model size and computational complexity, making it suitable for deployment on low-power devices.
In \cite{yao2023tl}, Yao et al. presented a lightweight based real-time traffic light detection method. The proposed TL-detector utilized an enhanced backbone to gather additional information and reduce computation. It was evaluated on their private dataset and achieved the detection speed of 277 frames-per-second. Nevertheless, the precision is still a limitation as reported 73.24\%.

\section{METHOD}

This paper presents a two-stage approach for traffic light detection and recognition,
focusing on individual signal bulbs. As illustrated in Fig.~\ref{fig:pipline}, the first stage employs a color learning technique to augment the training dataset with more challenging samples. These expanded datasets are then used to train various traffic light detection networks, and the resulting models are integrated using ensemble learning to identify signal light positions. In the second stage, detected traffic light candidate regions are passed to a classification network to determine the traffic signal status (red, yellow, green, arrow left, arrow right, arrow straight, false positive).

\subsection{Color Learning}

\begin{figure}[t]
  \centering
  \includegraphics[width=\columnwidth]{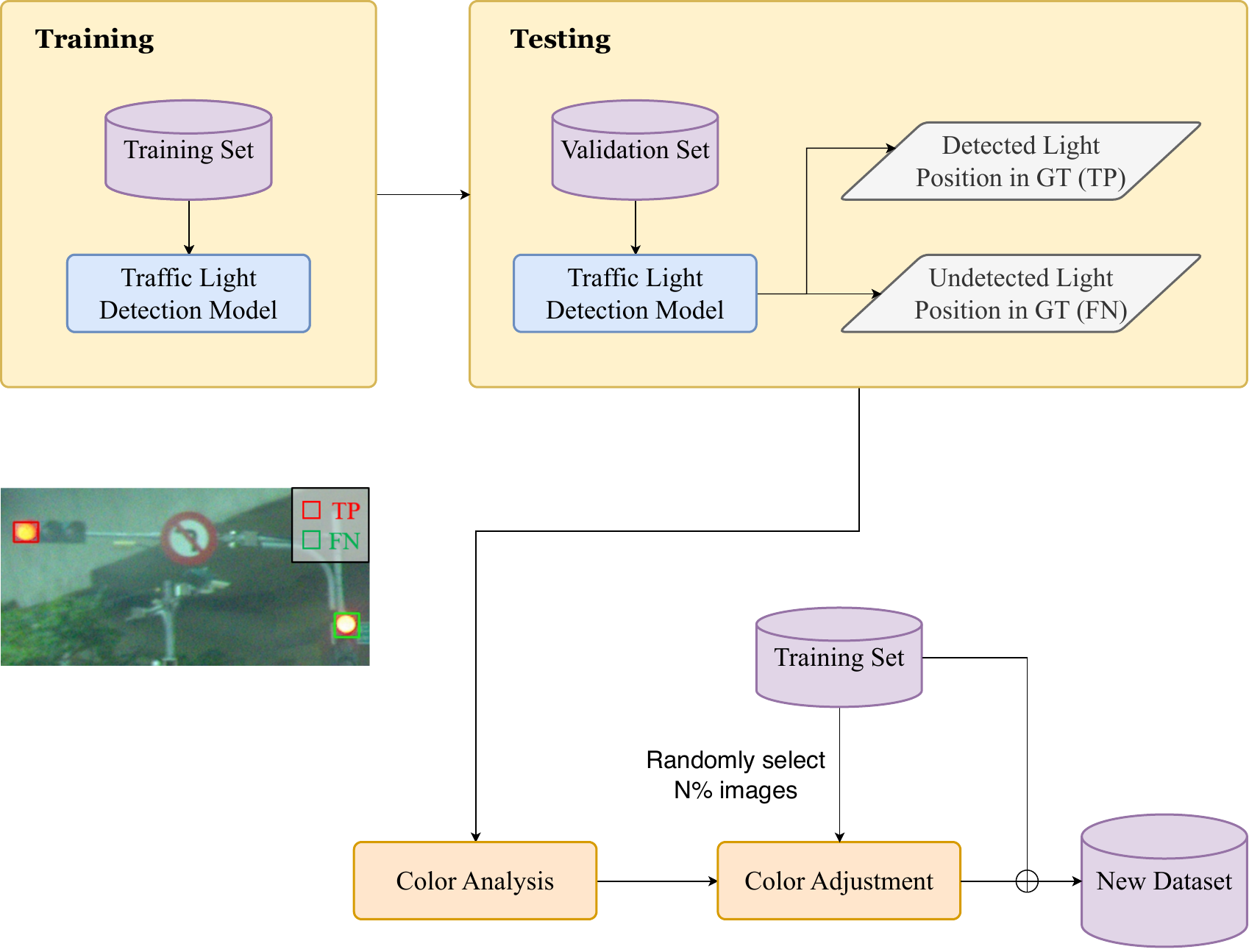}
  \caption{The system flowchart for data augmentation based on learning color characteristics from validation data. The discrepancy between false positives (FP) and false negatives (FN) is used to generate new image samples.}
  \label{fig:color learning}
\end{figure}

\begin{figure}[t]
  \centering
  \includegraphics[width=.45\columnwidth]{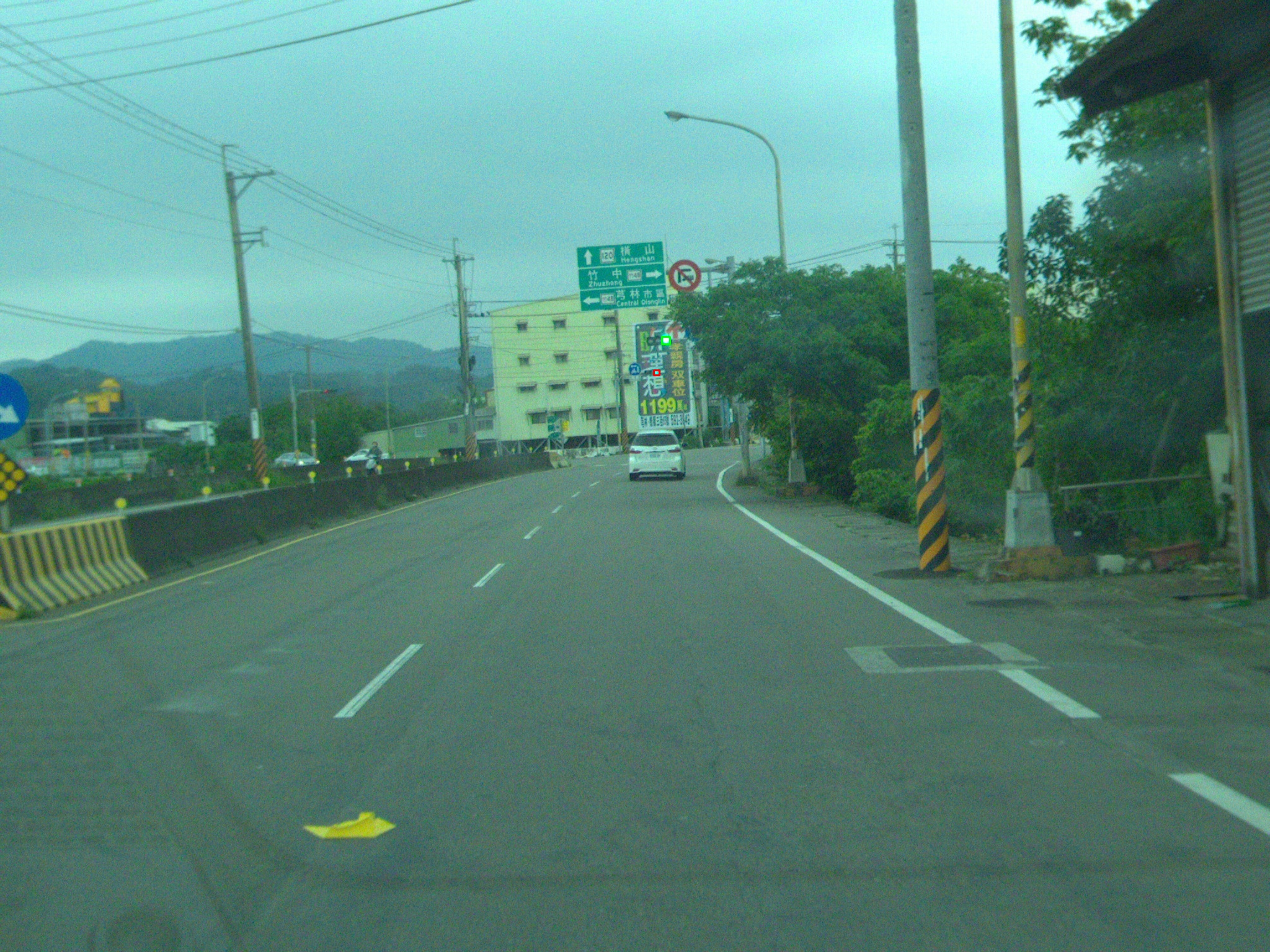}\hspace{2pt}
  \includegraphics[width=.45\columnwidth]{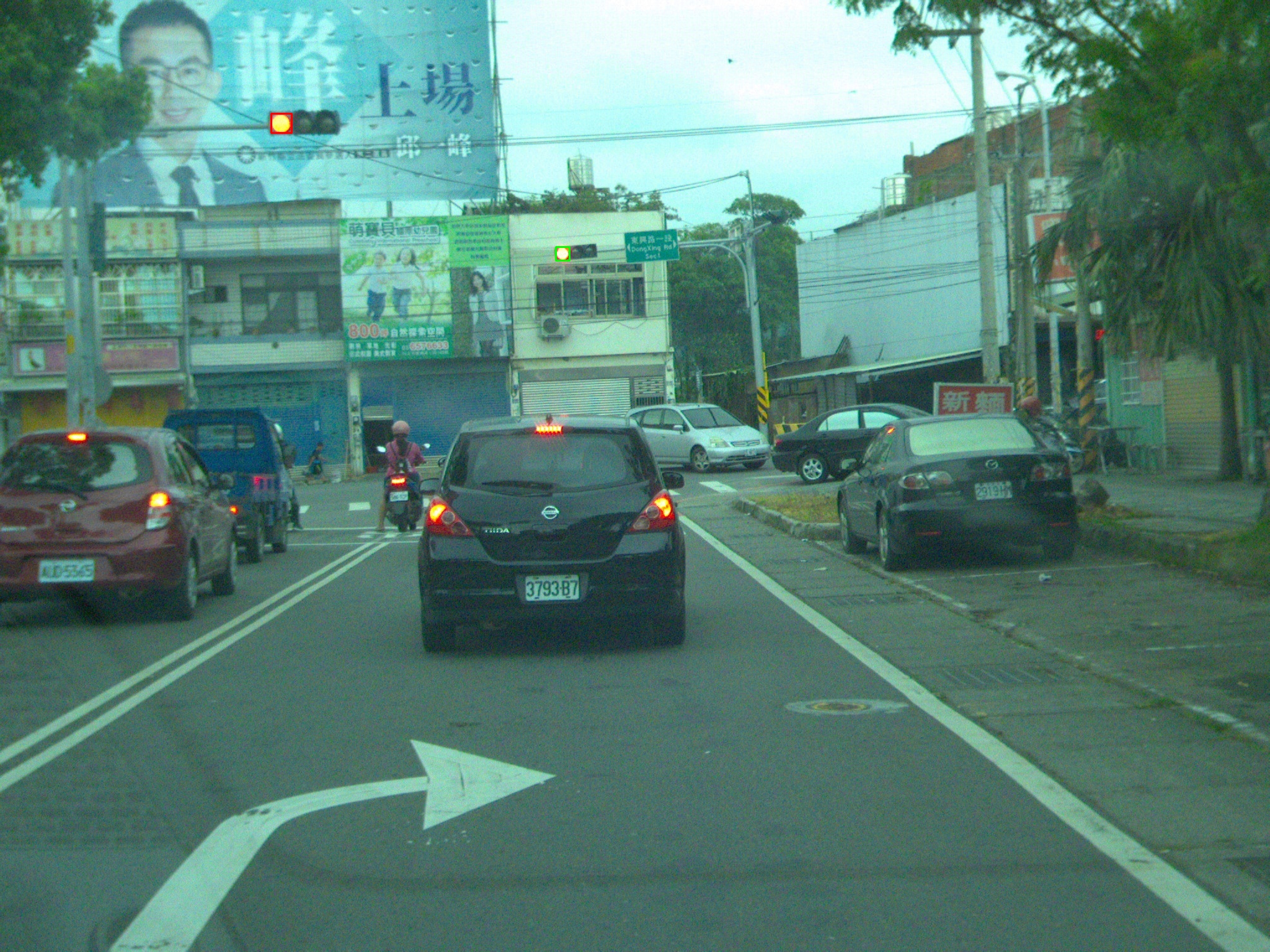} \\ \smallskip
  \includegraphics[width=.45\columnwidth]{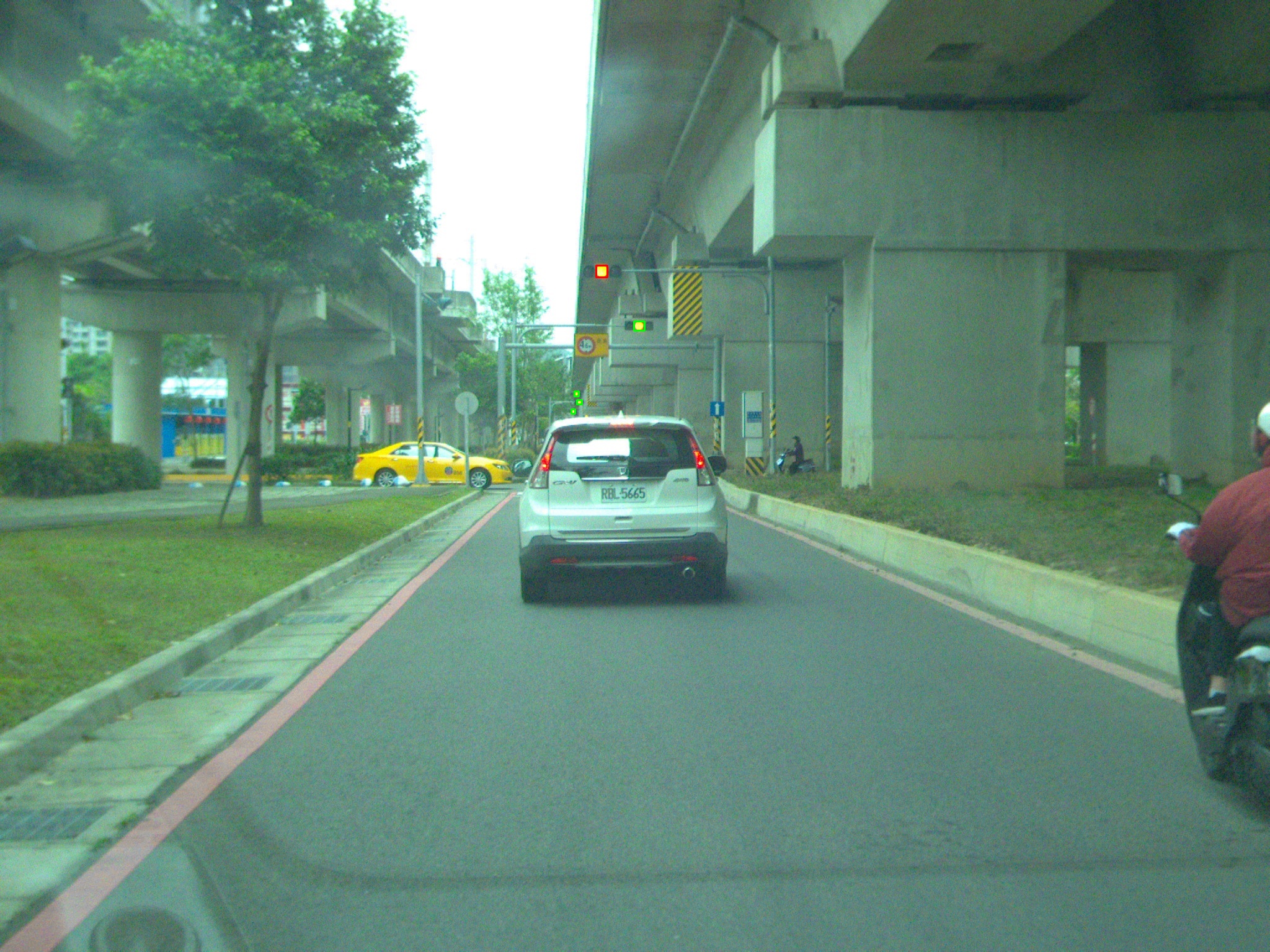}\hspace{2pt}
  \includegraphics[width=.45\columnwidth]{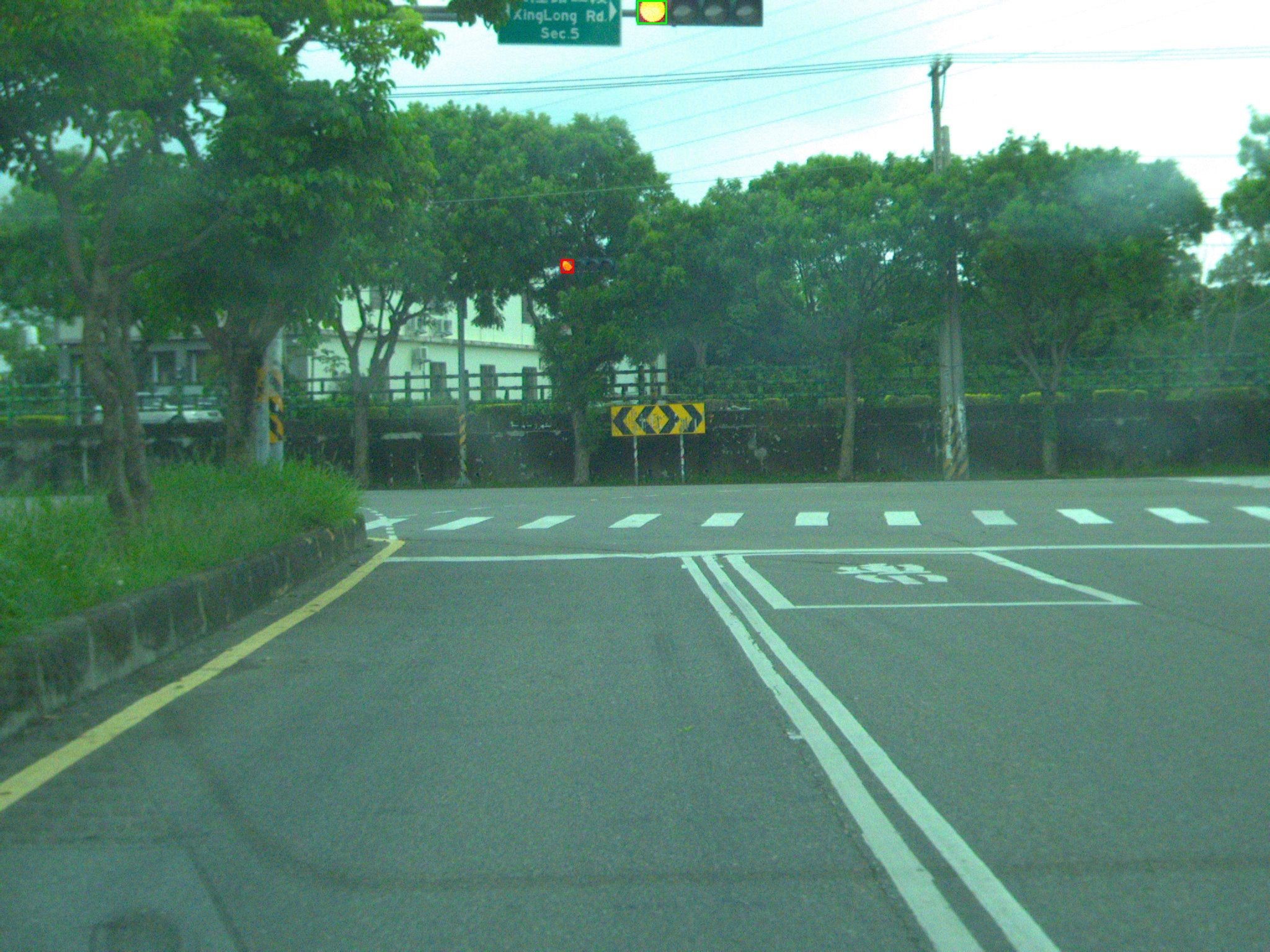}
  \caption{Detected and undetected traffic lights are visually represented by red and green bounding boxes, respectively.}
  \label{fig:TPFN}
\end{figure}

Our color learning technique aims to identify differences between true positives (TP) and false negatives (FN) in the HSV color space from ground-truth data.
These discrepancies are then used to adjust colors in labeled samples, augmenting the training dataset. Fig.~\ref{fig:color learning} illustrates the color learning pipeline. Initially, a traffic light detection model is trained and validated on separate datasets. True positives and false negatives are extracted from validation results based on ground-truth information. By analyzing the color characteristics of detected and undetected traffic light regions, new training samples are generated. A percentage of images undergo color adjustment to augment the training dataset, incorporating diverse color distributions as depicted in Fig.~\ref{fig:TPFN}.

\begin{figure}[t]
  \centering
  \includegraphics[width=.9\columnwidth]{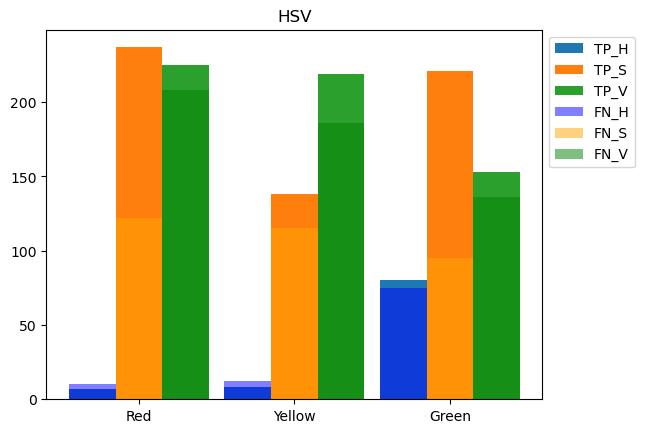}
  \caption{The mean values of hue, saturation, and brightness for true positives and false negatives in the validation set. As shown, there are significant differences in saturation between red and green traffic lights and in brightness between yellow and red traffic lights.}
  \label{fig:val_HSV}
\end{figure}

Color analysis is often more intuitive in the HSV color space than in RGB.
Therefore, we converted regions of interest (ROIs) of traffic signals to HSV values and analyzed true positives and false negatives in terms of chromaticity, saturation, and brightness. To minimize background influence, we focused on the central 1/3 of ROIs for color distribution analysis. Fig.~\ref{fig:val_HSV} depicts the mean values of hue, saturation, and brightness for true positives and false negatives in the validation set. As summarized in Table~\ref{table:HSV_sub}, significant differences in saturation for red and green lights and in brightness for red and yellow lights were observed. These variations likely contribute to the lower detection rates for red traffic lights observed in our experiments.

\begin{table}[t]
  \centering
  \caption{The mean value differences in HSV between true positives and false negatives in the validation set.}
  \label{table:HSV_sub}
  \begin{tabular}{lrrr}
    \toprule
    Category & Hue & Saturation & Value \\
    \midrule
    Red    & 3.0 & $-$115.0 & $-$17.0 \\
    Yellow & 4.0 & $-$23.0  & $-$33.0 \\
    Green  & 4.0 & $-$109.0 & $-$1.0  \\
    \bottomrule
  \end{tabular}
\end{table}

\begin{figure}[t]
  \centering
  \includegraphics[width=.9\columnwidth]{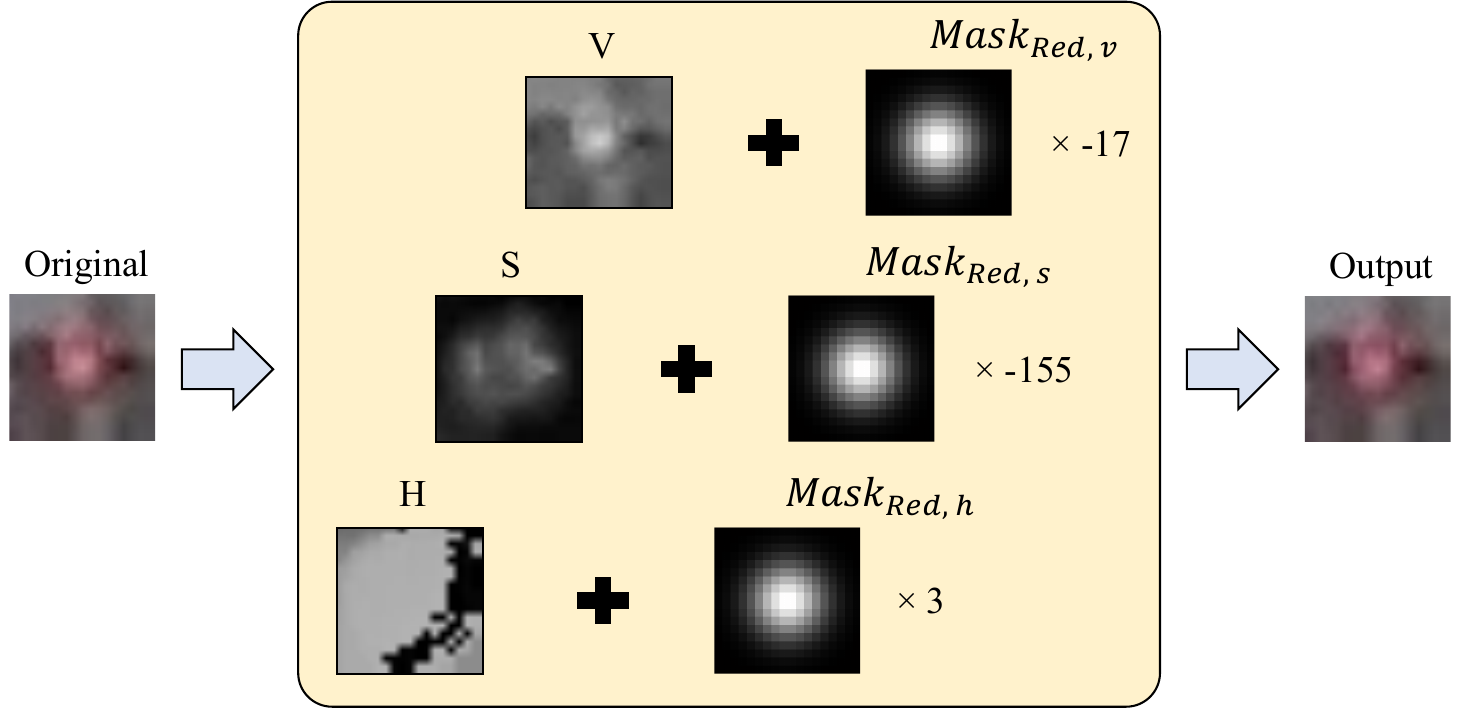}
  \caption{The schematic process of our color adjustment technique. The region of interest (ROI) is enlarged three times to preserve neighboring content within the input image. As an example for red traffic lights, the masks for hue, saturation, and value are 3, $-$155, and $-$17, respectively, as shown in Table~\ref{table:HSV_sub}.}
  \label{fig:aug}
\end{figure}

\begin{figure}[t]
  \centering
  \includegraphics[width=.85\columnwidth]{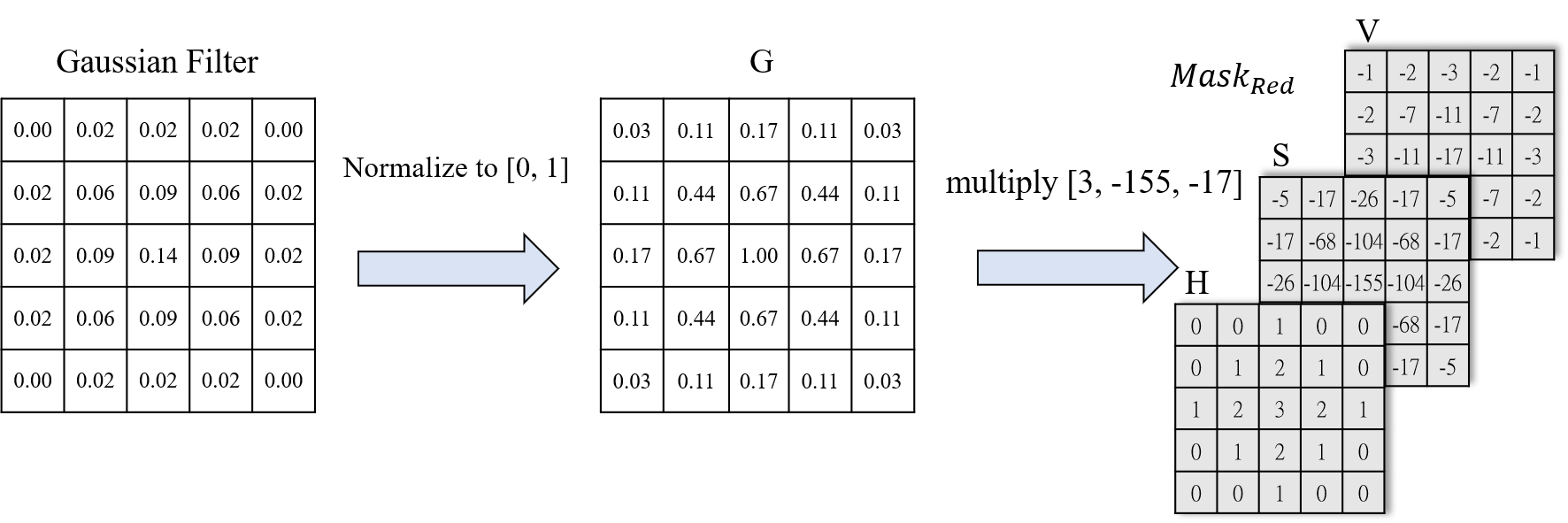}
  \caption{The pattern of a $5\times5$ red light mask.}
  \label{fig:mask}
\end{figure}

Based on the differences between true positives and false negatives observed in the validation set, we adjust the color of training samples (each labeled traffic light) using a mask of the sample size calculated as follows:
\begin{equation}
  M_{s, c} = (\mu_{s,c} (FN) - \mu_{s,c}(TP)) \cdot G
  \label{eq:1}
\end{equation}
where $s$ represents red, yellow, and green lights, and $c$ denotes hue, saturation, and value. $G$ is a two-dimensional Gaussian kernel of the sample size used to smooth the augmented traffic lights. Fig.~\ref{fig:aug} illustrates the implementation details for a red light. To construct an $n \times n$ mask for light bulb filtering, we standardize an $n \times n$ Gaussian kernel to have values within the range $[0, 1]$. The mask is then derived by multiplying the Gaussian kernel with the HSV color difference defined by \eqref{eq:1}.
An example of $5 \times 5$ mask adopted in the implementation is depicted in Fig.~\ref{fig:mask}.

\begin{figure}[t]
  \centering
  \begin{subfigure}[b]{0.48\columnwidth}
    \centering
    \includegraphics[width=\linewidth]{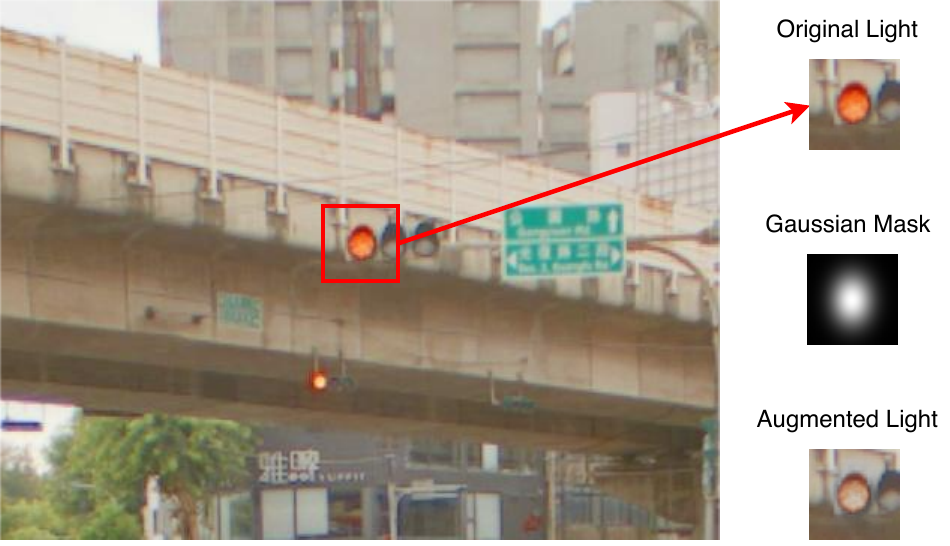}
    \caption{}
    \label{fig:aug:1}
  \end{subfigure}\hfill
  \begin{subfigure}[b]{0.48\columnwidth}
    \centering
    \includegraphics[width=\linewidth]{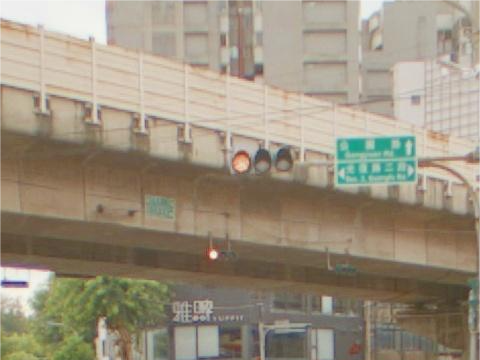}
    \caption{}
    \label{fig:aug:2}
  \end{subfigure}
  \caption{An image with two traffic lights for color adjustment. (a) The process of our color adjustment technique. (b) The color adjustment result for data augmentation. The data augmentation scheme is carried out with a random selection of 30\% training samples.}
  \label{fig:augment}
\end{figure}

Note that the ROI is enlarged three times in both horizontal and vertical directions to preserve the content of surrounding areas in the original image. This process can be applied to $n$ traffic lights within an image to generate standardized augmented data:
\begin{equation}
  I_{aug} = I_{org} + \hat{M}_{s,c}^i, \quad i = 1, \cdots, n
  \label{eq:2}
\end{equation}
where $\hat{M}_{s,c}^i$ is the $i$-th traffic light mask of $M_{s,c}$ represented in the whole image. Fig.~\ref{fig:augment} shows an image with two traffic lights that undergo color adjustment. The processed traffic light on the original image and the augmented output results are illustrated in Figs.~\ref{fig:aug:1} and \ref{fig:aug:2}, respectively. This data augmentation scheme is implemented by randomly selecting 30\% of training samples, as indicated in Fig.~\ref{fig:color learning}.

\subsection{Traffic Light Detection with Ensemble Learning}

To enhance the performance of our fundamental traffic light detection framework,
we employ ensemble learning. This technique combines multiple models to create a more powerful and predictive network structure \cite{dietterich2002ensemble}. Ensemble learning methods are generally categorized into bagging, boosting, and stacking. In this work, we adopt the boosting approach and apply it to three basic network models.

\begin{figure}[t]
  \centering
  \includegraphics[width=\columnwidth]{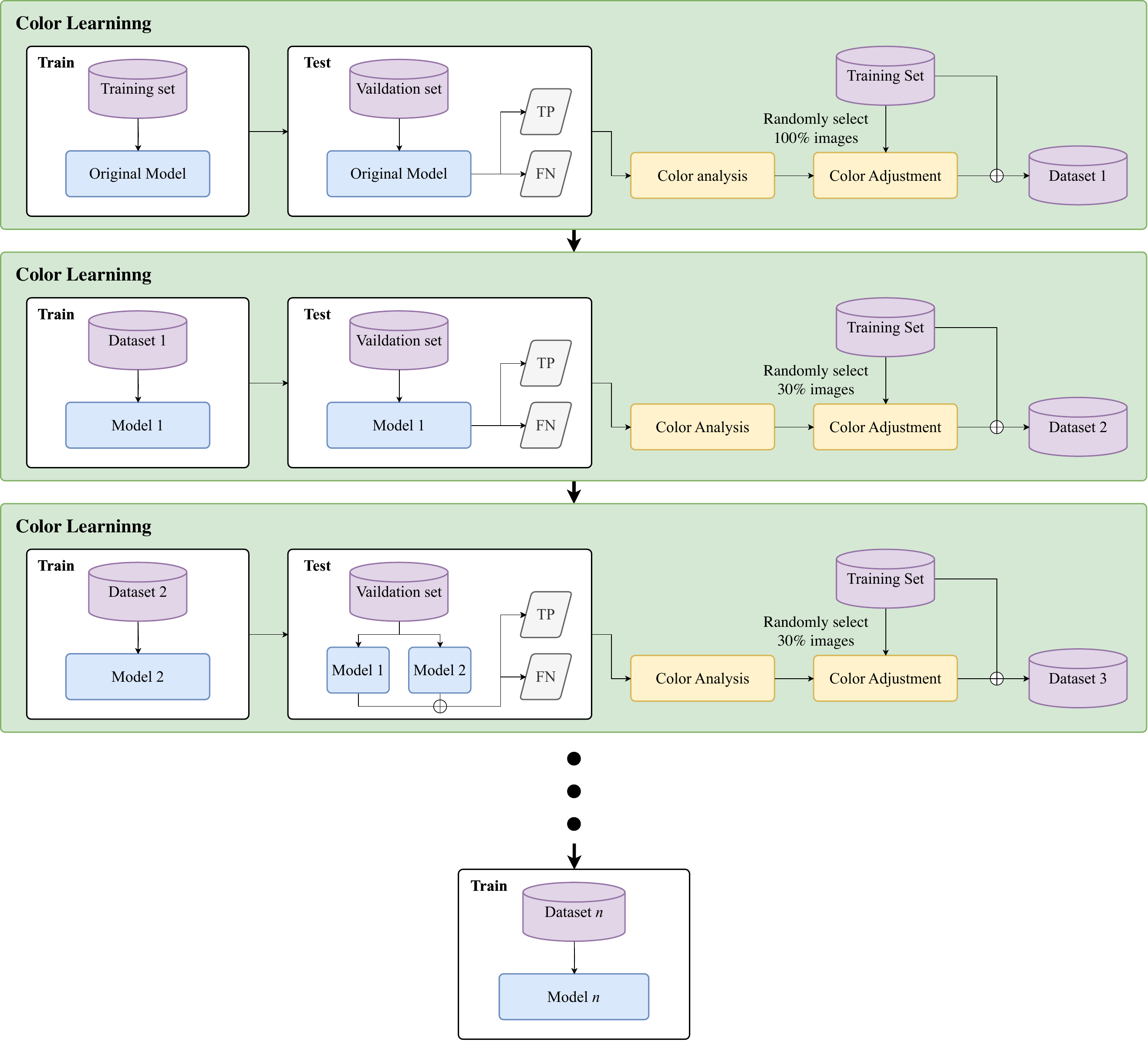}
  \caption{The system flowchart of our ensemble learning framework. Color analysis can be performed multiple times for data augmentation. In our implementation, we conducted three rounds of data augmentation for training and validation.}
  \label{fig:ensamble}
\end{figure}

Fig.~\ref{fig:ensamble} illustrates the system flowchart of our ensemble learning approach for traffic light detection.
Boosting weights are increased for incorrectly classified data from previous weak classifiers, enabling subsequent models to learn from these errors. We employ color-based data augmentation to expand the training dataset with examples that previous models struggle to detect, creating a new dataset for training the next model. Our current implementation uses three models (Model 1, Model 2, and Model 3) for traffic light detection. After the third dataset augmentation, we use both Model 1 and Model 2 to test the validation set, expecting the new dataset to contain features that were not detected by the previous models. Finally, the classification results from multiple models are weighted using boosting. As our primary goal at this stage is to minimize false negatives (even if it means accepting higher false positives), we combine the ROIs from all three models to determine the final traffic light detection output.

\begin{figure}[t]
  \centering
  \begin{subfigure}[b]{0.31\columnwidth}
    \centering
    \includegraphics[width=\linewidth]{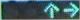}
    \caption{}
  \end{subfigure}\hfill
  \begin{subfigure}[b]{0.31\columnwidth}
    \centering
    \includegraphics[width=\linewidth]{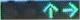}
    \caption{}
  \end{subfigure}\hfill
  \begin{subfigure}[b]{0.31\columnwidth}
    \centering
    \includegraphics[width=\linewidth]{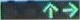}
    \caption{}
  \end{subfigure}
  \caption{Color adjustment results obtained from the (a) first, (b) second, and (c) third data augmentation rounds. While the visual differences may be subtle, the augmentation process effectively increases sample diversity, contributing to improved model generalization.}
  \label{fig:colorchange}
\end{figure}

We employ YOLOv7 \cite{wang2022yolov7} as the object detection network. Due to the imbalance in the dataset, which contains significantly more green and arrow lights, we train a three-class network using the traffic light colors (red, yellow, and green). As shown in Fig.~\ref{fig:ensamble}, color analysis and data augmentation are performed three times for ensemble learning. Fig.~\ref{fig:colorchange} demonstrates the color adjustment results using \eqref{eq:1}. The images are synthesized by randomly selecting 100\%, 30\%, and 30\% of samples from the original dataset for the first, second, and third augmentations, respectively. Table~\ref{table:modelsize} lists the sizes of the original and three new datasets. These four datasets are used to train the three models, enabling them to learn diverse traffic light features generated through our proposed color-based data augmentation scheme.

\begin{table}[t]
  \centering
  \caption{The sizes of the original and three augmented datasets.}
  \label{table:modelsize}
  \small
  \setlength{\tabcolsep}{4pt}
  \begin{tabular}{lrrrr}
    \toprule
    & Original & Dataset 1 & Dataset 2 & Dataset 3 \\
    \midrule
    Frame  & 31,592 & 63,184 & 40,970 & 41,064 \\
    Red    & 31,823 & 63,646 & 41,282 & 41,392 \\
    Yellow & 3,329  & 6,658  & 4,291  & 4,304  \\
    Green  & 37,450 & 74,900 & 48,505 & 48,810 \\
    \bottomrule
  \end{tabular}
\end{table}

\begin{figure}[t]
  \centering
  \begin{subfigure}[b]{0.23\columnwidth}\centering
    \includegraphics[width=\linewidth]{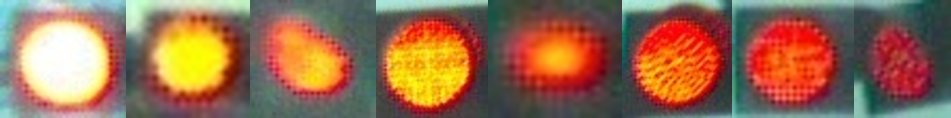}\caption{}\end{subfigure}\hfill
  \begin{subfigure}[b]{0.23\columnwidth}\centering
    \includegraphics[width=\linewidth]{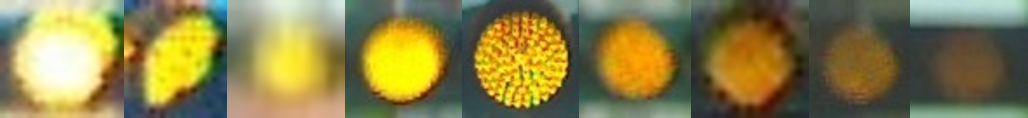}\caption{}\end{subfigure}\hfill
  \begin{subfigure}[b]{0.23\columnwidth}\centering
    \includegraphics[width=\linewidth]{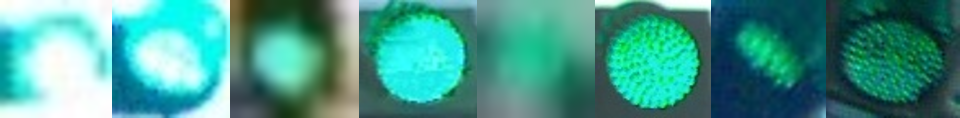}\caption{}\end{subfigure}\hfill
  \begin{subfigure}[b]{0.23\columnwidth}\centering
    \includegraphics[width=\linewidth]{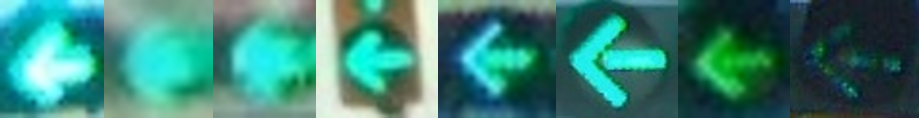}\caption{}\end{subfigure}\\[2pt]
  \begin{subfigure}[b]{0.23\columnwidth}\centering
    \includegraphics[width=\linewidth]{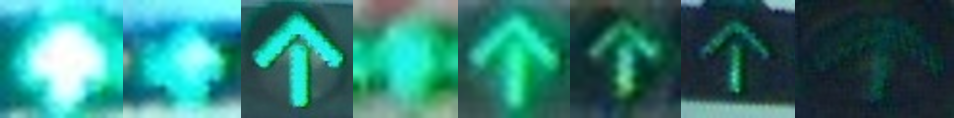}\caption{}\end{subfigure}\hfill
  \begin{subfigure}[b]{0.23\columnwidth}\centering
    \includegraphics[width=\linewidth]{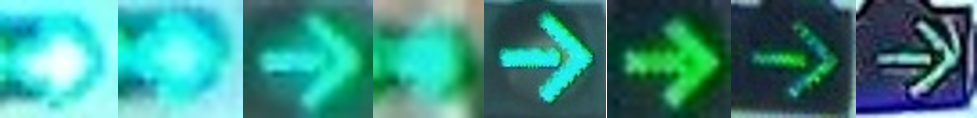}\caption{}\end{subfigure}\hfill
  \begin{subfigure}[b]{0.23\columnwidth}\centering
    \includegraphics[width=\linewidth]{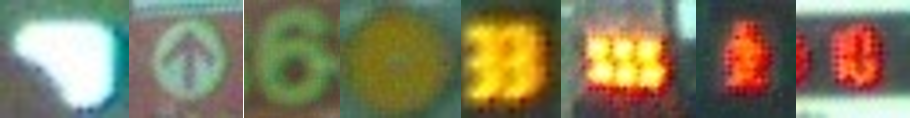}\caption{}\end{subfigure}\hfill
  \hspace*{0.23\columnwidth}
  \caption{Examples of the first stage detection results, which are used as input for the second stage recognition. The results include seven classes: (a) red, (b) yellow, (c) green, (d) arrow left, (e) arrow straight, (f) arrow right, and (g) false positive.}
  \label{fig:inputsample}
\end{figure}

Following the detection of traffic light candidates in the first stage,
the second stage involves traffic light recognition. Our traffic light classification system categorizes signals into seven classes: red, yellow, green, arrow left, arrow right, arrow straight, and false positive. Unlike traditional traffic light detection techniques that classify traffic lights from entire images, we perform classification exclusively on cropped candidate traffic light regions using YOLOv7. The detection output from the first stage is divided into training, validation, and testing sets in a 6:2:2 ratio for traffic light recognition. Fig.~\ref{fig:inputsample} shows some examples of classification results. False positives often include commonly encountered objects in road scenes, such as brake lights, text on signage, reflectors separating the island, pedestrian lights, and countdown timers on traffic lights.

\section{DATASETS}

This paper focuses on the detection of individual traffic lights.
Most publicly available datasets originate from Europe and the United States, primarily annotating traffic lights as light boxes, which does not align with our specific requirements.
Thus, we utilize publicly available datasets that we have re-annotated.
To ensure the applications are more relevant to real-world scenarios, we also use a private dataset of Taiwan road scene images for our experiments.

\begin{table*}[t]
  \centering
  \caption{Summary of public traffic light datasets (LARA, LISA, WPI, Bosch, DriveU, and South Korea) currently available for evaluation.}
  \label{tab:public_dataset}
  \begin{tabular}{lcccccc}
    \toprule
    & LARA & LISA & WPI & Bosch & DriveU & South Korea \\
    \midrule
    Resolution & $640\times480$ & $1280\times960$ & $1920\times1080$ & $1280\times720$ & $2048\times1024$ & $2040\times1086$ \\
    Images     & 11,179 & 43,007 & -- & 13,427 & -- & 25,882 \\
    Classes    & 4 & 7 & 8 & 13, 4 & 620 & 5 \\
    Arrow      & -- & \checkmark & \checkmark & \checkmark & \checkmark & \checkmark \\
    \midrule
    Total      & 39,641 & 4,192 & 23,549 & 4,634 & 8,852 & 7,237 \\
    \bottomrule
  \end{tabular}
\end{table*}

\subsection{Public Datasets}

The network models require a substantial amount of data for training, and constructing a complete dataset often involves significant time and labor.
In Table~\ref{tab:public_dataset}, we compare various public traffic light datasets adopted in existing research.
\begin{itemize}
\item \textbf{LaRa Traffic Lights Recognition Public Benchmark}\footnote{\url{http://www.lara.prd.fr/benchmarks/trafficlightsrecognition}}: Released in 2010 by the French joint research unit La Route Automatis\'ee, this dataset was collected in Paris, France. With a resolution of $640 \times 480$, it consists of 11,179 images labeled into four categories: red light, yellow light, green light, and blurred. It also includes object IDs to be used for tracking algorithm evaluation.
\item \textbf{LISA Traffic Light Dataset} \cite{philipsen2015traffic}: Released in 2015 by University of California, San Diego, this dataset was collected in San Diego, California, USA. With a resolution of $1280 \times 960$, it consists of 43,007 images, extracted from thirteen daytime videos and five nighttime videos. The images are labeled into seven categories: red light, red left arrow light, yellow light, yellow left arrow light, green light, green straight arrow light, and green left arrow light.
\item \textbf{WPI Traffic Light Dataset} \cite{chen2016accurate}: Released in 2016 by Worcester Polytechnic Institute, this dataset was collected in Worcester, Massachusetts, USA. With a resolution of $1920 \times 1080$, it is labeled into eight categories: red light, red light negative sample, red left arrow light, green light, green light negative sample, green straight arrow light, green left arrow light, and green right arrow light.
\item \textbf{Bosch Small Traffic Lights Dataset} \cite{behrendt2017deep}: Released in 2017 by Bosch North America Research, this dataset was collected in seventeen cities in the San Francisco Bay Area, California, USA. With a resolution of $1280 \times 720$, it consists of 13,427 images labeled into thirteen categories: red light, red straight arrow, red left arrow, red straight and left arrow, red right arrow, yellow light, green light, green straight arrow, green left arrow, green straight and left arrow, green straight and right arrow, green right arrow, and off.
\item \textbf{DriveU Traffic Light Dataset} \cite{fregin2017feature}: Released in 2017 by a joint innovation center of Daimler AG and the University of Ulm, this dataset was collected in eleven cities across Germany. With a resolution of $2048 \times 1024$, images are labeled using a six-digit code, where each digit represents a different attribute: viewing angle, relevance/obscuration, traffic light orientation, traffic light category, light state, and light type. The light state category includes red, yellow, red-yellow, green, and off. The light type category includes round light, straight arrow, left turn arrow, straight and left turn arrow, right turn arrow, pedestrian, and bicycle.
\item \textbf{Traffic Light Dataset in South Korea}\footnote{\url{https://www.acelab.org/traffic-light-dataset}}: Collected by the Korean ACE Lab, this dataset was captured in 25 different regions of Seoul, South Korea. With a resolution of $2040 \times 1086$, it consists of 25,882 images labeled into five categories: red light, red light with green left arrow, yellow light, green light, and green light with green left arrow.
\end{itemize}

\subsection{Private Dataset}

To enhance the effective learning of network models and make them more adaptable to road scene conditions, we create a new Taiwanese traffic light dataset for evaluation.
We select two major commuting routes for data collection: Industrial Technology Research Institute to Hsinchu HSR Station, and National Chung Cheng University to Chiayi HSR Station.
Using cameras with various focal length settings, we capture images under different weather conditions.
Compared to the public datasets introduced in the previous section, the traffic lights in our dataset are often blurry and smaller, presenting a more challenging scenario.
Our dataset is labeled with six categories: red light, yellow light, green light, left arrow light, straight arrow light, and right arrow light.
Considering that some traffic lights might be occluded by other objects, we assign a `difficult' attribute to these cases.
The detailed information of our dataset is tabulated in Table~\ref{table:ourdataset}.
Among the 13 video sequences, we assign `003' to `013' to the training set, while `001' and `002' are designated as the testing set.
The testing set comprises a total of 6,891 images captured during daytime using a Basler aca2040-35gc camera equipped with a Tamron 12VM612 6-12mm zoom lens set at a focal length of 12mm. The image resolution is $2048 \times 1536$.

\begin{table*}[t]
  \centering
  \caption{The statistics of our private traffic light dataset. It contains 13 video sequences collected from driving scenes. Sequences 001--009 have a resolution of $2048\times1536$ and sequences 010--013 have a resolution of $1440\times928$.}
  \label{table:ourdataset}
  \small
  \setlength{\tabcolsep}{4pt}
  \begin{tabular}{lrrrrrrrrrrrrr}
    \toprule
    & 001 & 002 & 003 & 004 & 005 & 006 & 007 & 008 & 009 & 010 & 011 & 012 & 013 \\
    \midrule
    Frame    & 4,080 & 6,891 & 1,593 & 4,776 & 7,881 & 1,871 & 1,892 & 1,076 & 100 & 464 & 1,173 & 1,128 & 1,463 \\
    Red      & 1,320 & 10,619 & 661 & 2,719 & 11,170 & 748 & 1,262 & 1,129 & 51 & 345 & 740 & 1,394 & 2,130 \\
    Yellow   & 329 & 1,503 & 676 & 408 & 1,300 & 592 & 356 & 192 & 18 & 71 & 50 & 84 & 110 \\
    Green    & 1,168 & 1,726 & 535 & 2,257 & 3,375 & 493 & 556 & 291 & 38 & 195 & 29 & 254 & 255 \\
    Left     & 206 & 535 & 179 & 466 & 34 & 78 & 69 & 15 & 0 & 0 & 1 & 0 & 535 \\
    Straight & 623 & 2,380 & 555 & 1,628 & 385 & 455 & 186 & 75 & 33 & 69 & 57 & 146 & 2,380 \\
    Right    & 610 & 1,905 & 553 & 1,379 & 385 & 284 & 226 & 57 & 33 & 69 & 57 & 87 & 1,905 \\
    \bottomrule
  \end{tabular}
\end{table*}

\section{EXPERIMENTS}

Our proposed traffic light detection method focuses on identifying individual signal bulbs,
with a particular emphasis on arrow lights. However, most public datasets like Lara, WPI \cite{chen2016accurate}, and TL-Seoul provide labels for entire traffic light bounding boxes instead of individual lights. To address this, we re-labeled these datasets with single signal light annotations. Additionally, we created a private dataset consisting of road scene images captured in Taiwan. Compared to public datasets, our private dataset features more challenging real-world scenarios with vague, small, and difficult-to-detect traffic lights.
It contains 13 video sequences with a total of 34,388 image frames captured at resolutions of $2048 \times 1536$ and $1440 \times 928$. The dataset is organized into six signal light categories: red, yellow, green, left, straight, and right. We also included an additional attribute, `difficult,' for partially occluded signal lights.

For our experiments, we divided twelve sequences into training and validation sets, using one sequence for testing. We also included the re-labeled Lara and WPI datasets, which feature individual signal light annotations for six classes, in the training set. To address the imbalance in our dataset, we selected 784 images from TL-Seoul and added them to the training set. Table~\ref{tab:label} summarizes the statistics of the training and validation sets, including the number of frames and lights from different datasets.

\begin{table}[t]
  \centering
  \caption{The statistics of the training and validation sets, including the number of frames and lights from different datasets.}
  \label{tab:label}
  \small
  \setlength{\tabcolsep}{3pt}
  \begin{tabular}{lrrrrr}
    \toprule
    & 003--013 & Lara & WPI & TL-Seoul & Total \\
    \midrule
    Frame    & 23,417 & 6,047 & 9,069 & 784   & 39,317 \\
    Red      & 22,349 & 8,935 & 8,357 & 56    & 39,697 \\
    Yellow   & 3,857  & 83    & 252   & 5     & 4,197  \\
    Green    & 8,278  & 8,081 & 7,190 & 1,779 & 25,328 \\
    Left     & 1,030  & 0     & 3,604 & 1,547 & 6,181  \\
    Straight & 4,099  & 0     & 4,753 & 0     & 8,852  \\
    Right    & 3,835  & 0     & 3,402 & 0     & 7,237  \\
    \bottomrule
  \end{tabular}
\end{table}

In the first stage,
we focus solely on color information for traffic light detection, treating arrow signals as green lights. Table~\ref{table:firststagedateset} summarizes the number of frames, red, yellow, and green lights used for training, validation, and testing in the first stage. Only the detection stage output is utilized in the second stage for traffic light classification, which includes six categories. Direct relabeling from raw dataset images is not feasible for the second stage, as cropped detection areas are required for annotation. Additionally, an extra class, `FP' (false positive), is introduced to account for false positives detected in the first stage. Table~\ref{table:TwoStageDataset} presents the statistics of the data used in the second stage.

\begin{table}[t]
  \centering
  \caption{The statistics of the training set, including the number of frames and lights used in the first detection stage.}
  \label{table:firststagedateset}
  \small
  \begin{tabular}{lrrrr}
    \toprule
    & Frame & Red & Yellow & Green \\
    \midrule
    Training   & 31,592 & 31,813 & 3,329 & 37,450 \\
    Validation & 7,725  & 7,874  & 868   & 9,302  \\
    Testing    & 6,891  & 10,679 & 1,503 & 6,546  \\
    \bottomrule
  \end{tabular}
\end{table}

\begin{table*}[t]
  \centering
  \caption{The statistics of the training, validation, and testing data used in the second classification stage.}
  \label{table:TwoStageDataset}
  \small
  \begin{tabular}{lrrrrrrrr}
    \toprule
    & Frame & Red & Yellow & Green & Left & Straight & Right & FP \\
    \midrule
    Training   & 12,646 & 5,388 & 890   & 1,086 & 322 & 1,515 & 1,060 & 2,385 \\
    Validation & 4,216  & 1,817 & 266   & 369   & 104 & 486   & 377   & 797   \\
    Testing    & 4,216  & 1,832 & 259   & 306   & 101 & 498   & 378   & 842   \\
    \midrule
    All        & 21,078 & 9,037 & 1,415 & 1,761 & 527 & 2,499 & 1,815 & 4,024 \\
    \bottomrule
  \end{tabular}
\end{table*}

A three-class YOLOv7 model is trained for traffic light detection (red, yellow, and green). In this stage, the primary objective is to identify as many lights as possible, minimizing false negatives rather than focusing on classification accuracy. Therefore, we evaluate the model using the miss rate $\mu$, defined as:
\begin{equation}
  \mu = 1-\frac{n}{TP + FN}
  \label{eq:missrate}
\end{equation}
where $n$ is the number of detected targets, TP is true positives, and FN is false negatives.
Using this simple approach, the miss rates for red, yellow, and green lights are 16.51\%, 46.38\%, and 12.68\%, respectively, with an average miss rate of 25.13\%.
Since the second stage of signal light classification relies solely on detected targets, minimizing miss rates across all classes is crucial.

\begin{figure}[t]
  \centering
  \begin{subfigure}[b]{0.48\columnwidth}
    \centering
    \includegraphics[width=\linewidth]{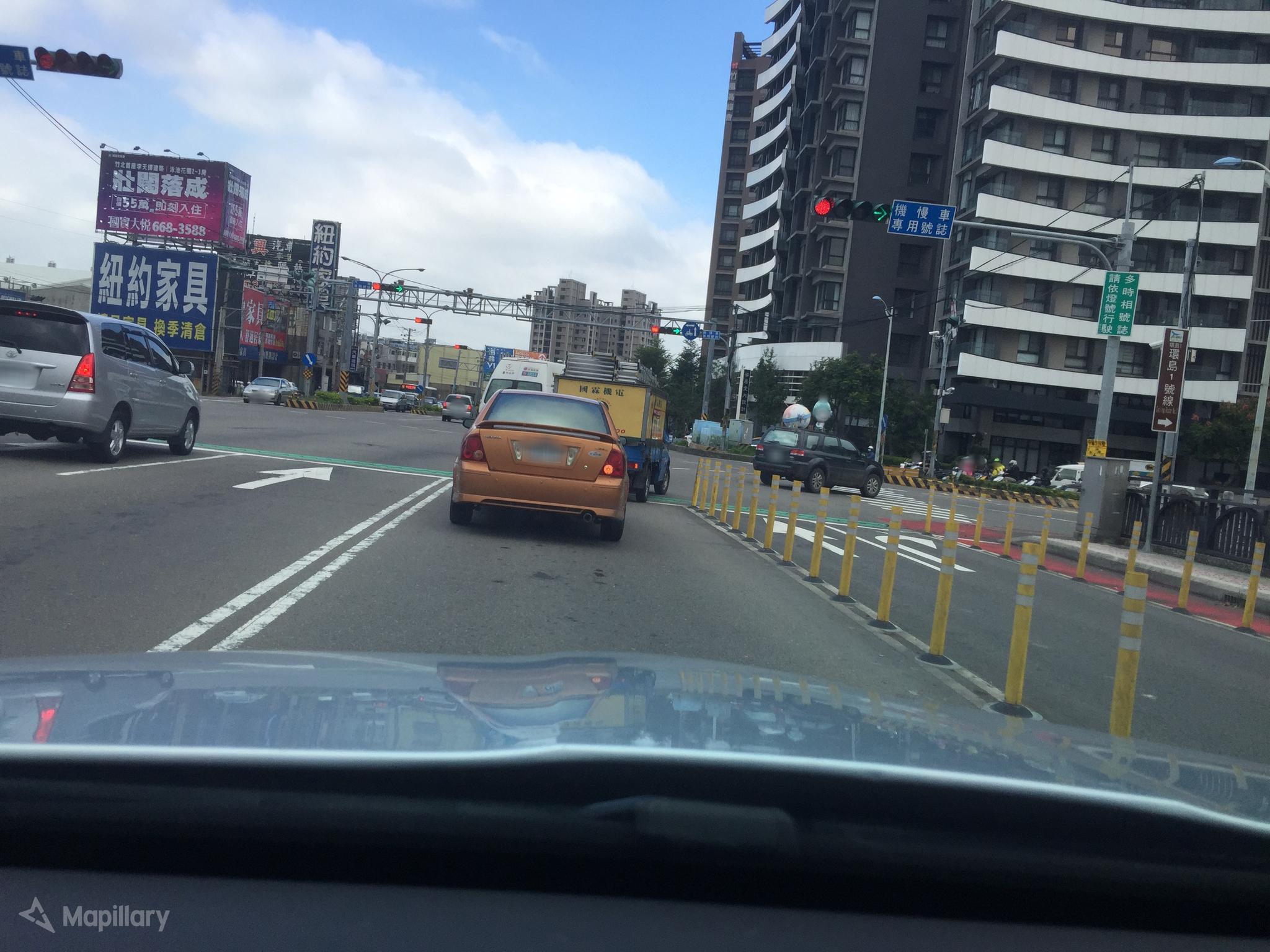}
    \caption{}
  \end{subfigure}\hfill
  \begin{subfigure}[b]{0.48\columnwidth}
    \centering
    \includegraphics[width=\linewidth]{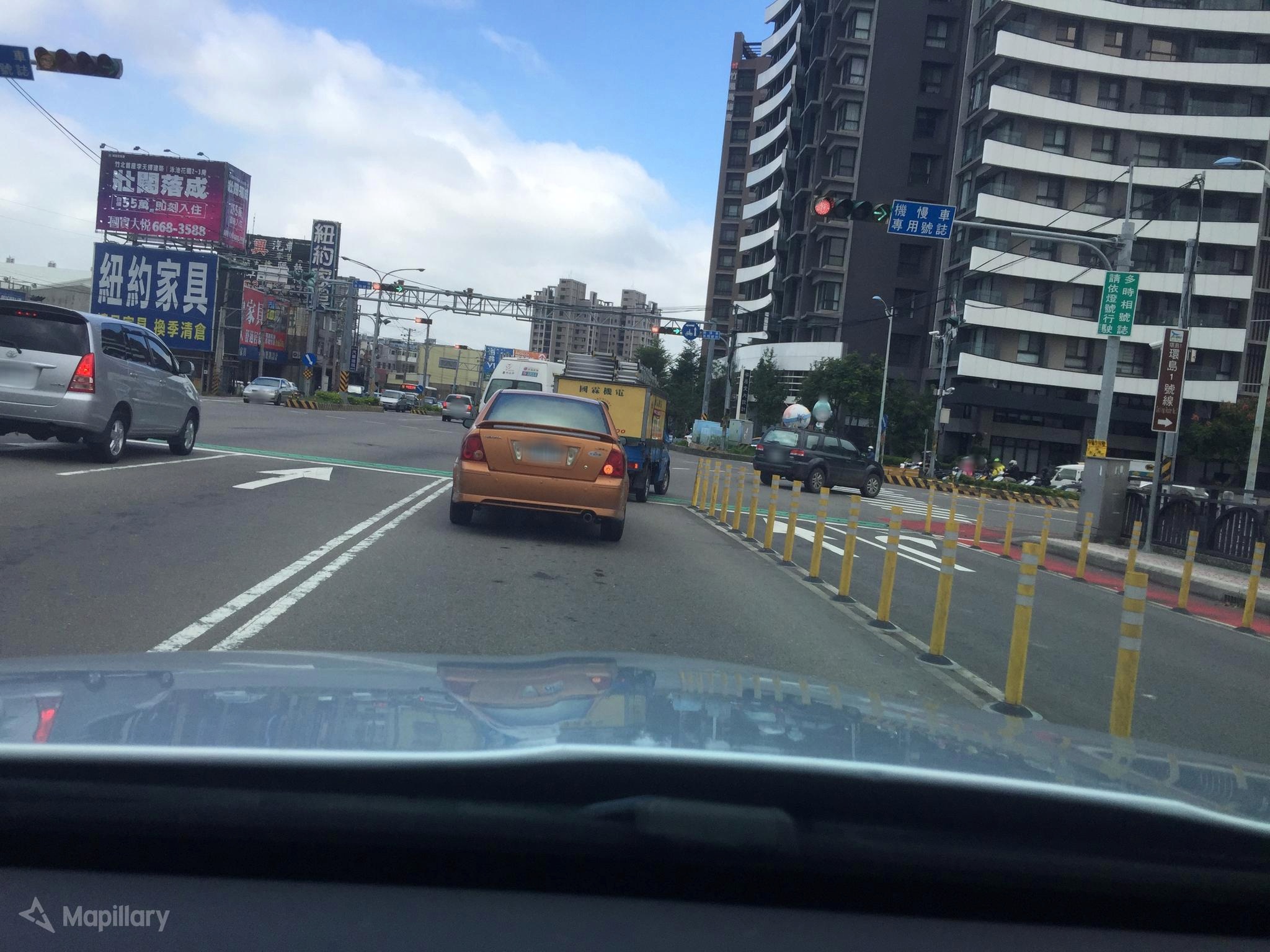}
    \caption{}
  \end{subfigure}
  \caption{A color-adjusted sample from the first augmented dataset: (a) the original image and (b) the color-adjusted image. It exhibits a challenging traffic light appearance due to color degradation.}
  \label{fig:dataaugmentresult}
\end{figure}

To reduce the miss rate of traffic light detection,
we employ color learning for data augmentation and ensemble learning, as illustrated in Fig.~\ref{fig:ensamble}. A new network model is trained using image samples augmented with the characteristics of missed targets. Table~\ref{table:modelsize} presents the sizes of the original and three augmented datasets. When using Model 1, trained on the first augmented dataset, for testing, the miss rates for red, yellow, and green lights are further reduced to 7.31\%, 6.56\%, and 1.79\%, respectively, with an average of 5.17\%. The color-adjusted images in the augmented datasets exhibit a challenging traffic light appearance due to color degradation. Fig.~\ref{fig:dataaugmentresult} shows an example of a color-adjusted image from the first augmented dataset, which resembles a challenging traffic light in terms of color degradation.

\begin{figure*}[t]
  \centering
  \includegraphics[width=.32\textwidth]{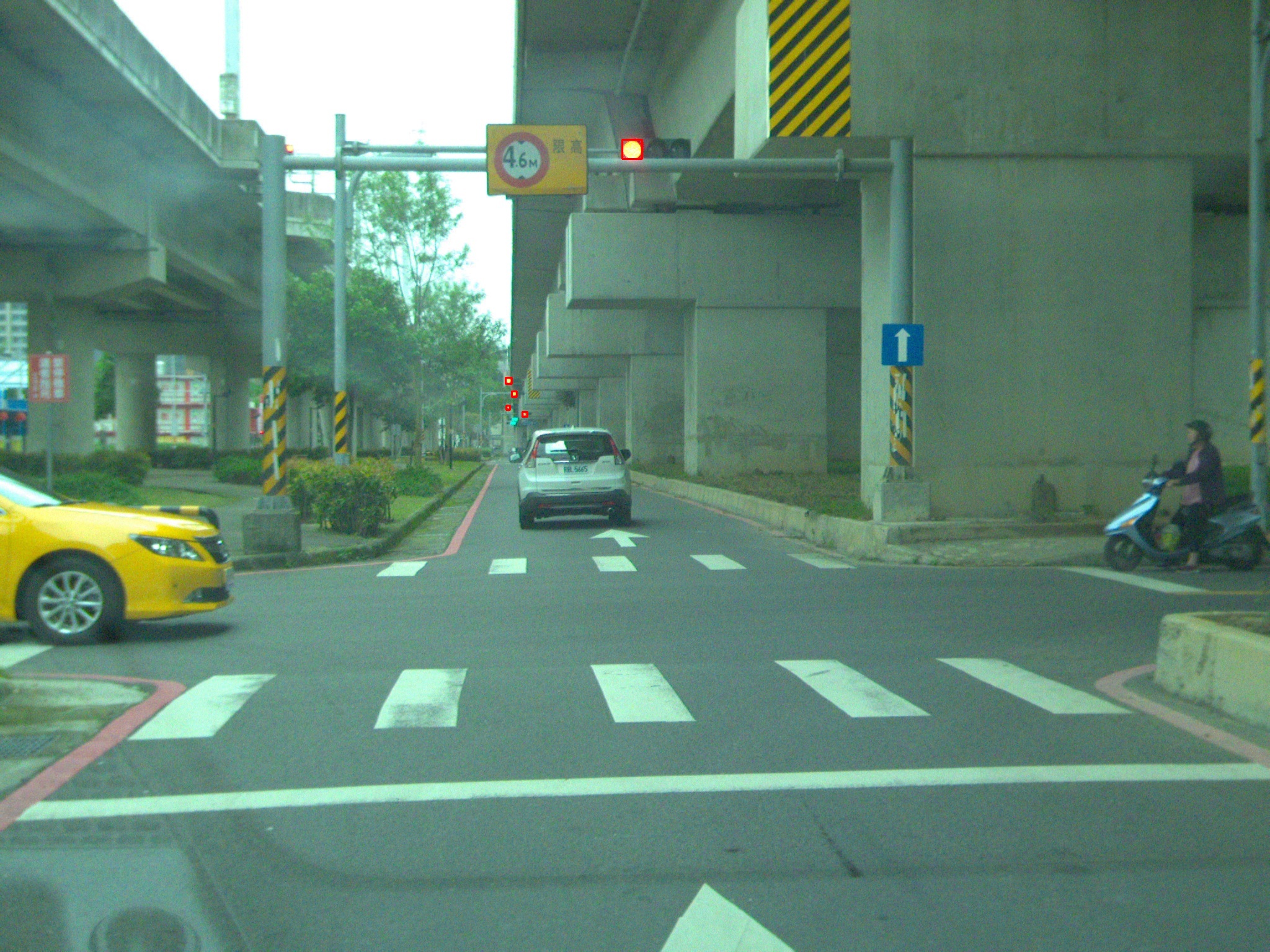}\hfill
  \includegraphics[width=.32\textwidth]{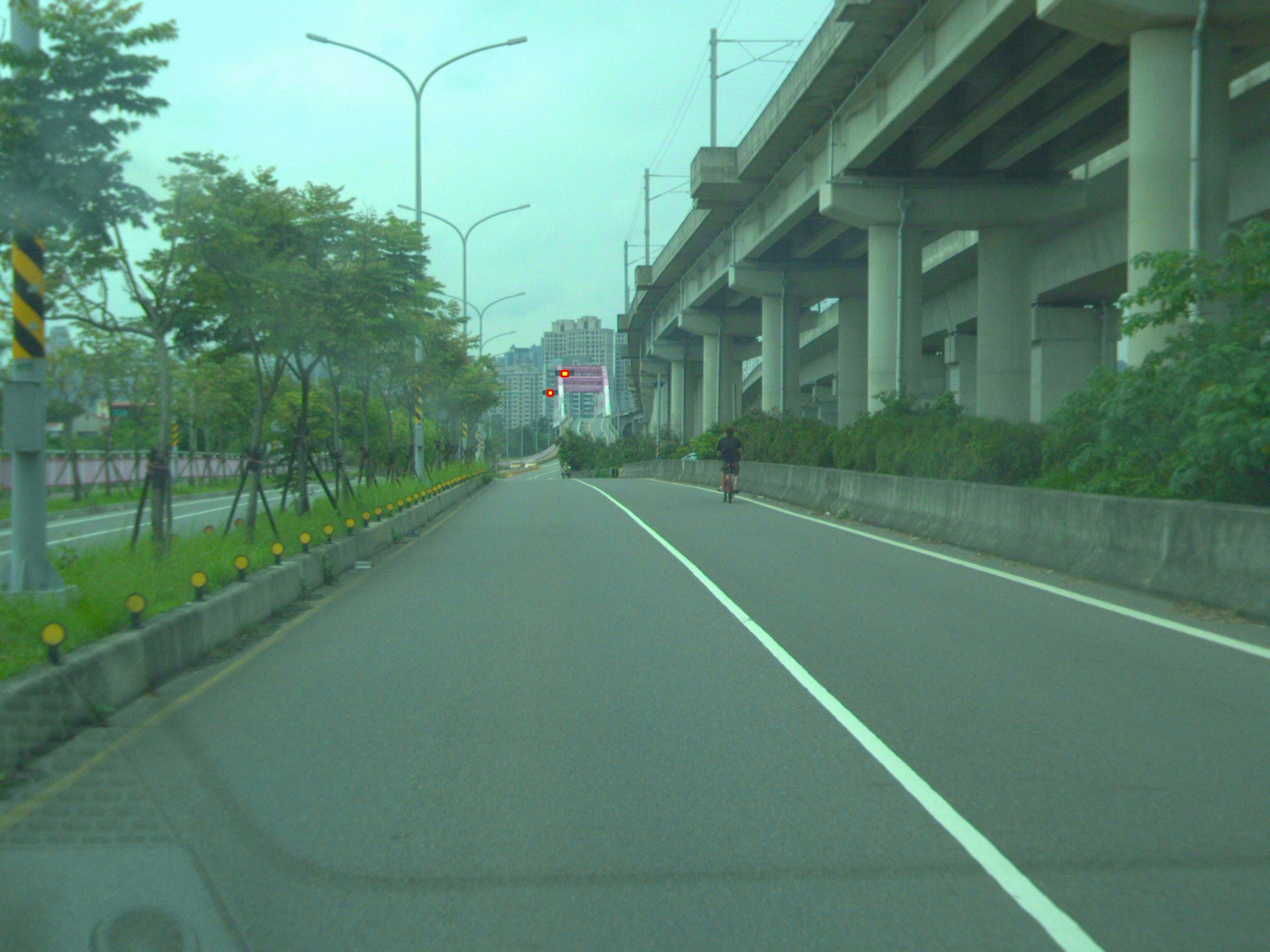}\hfill
  \includegraphics[width=.32\textwidth]{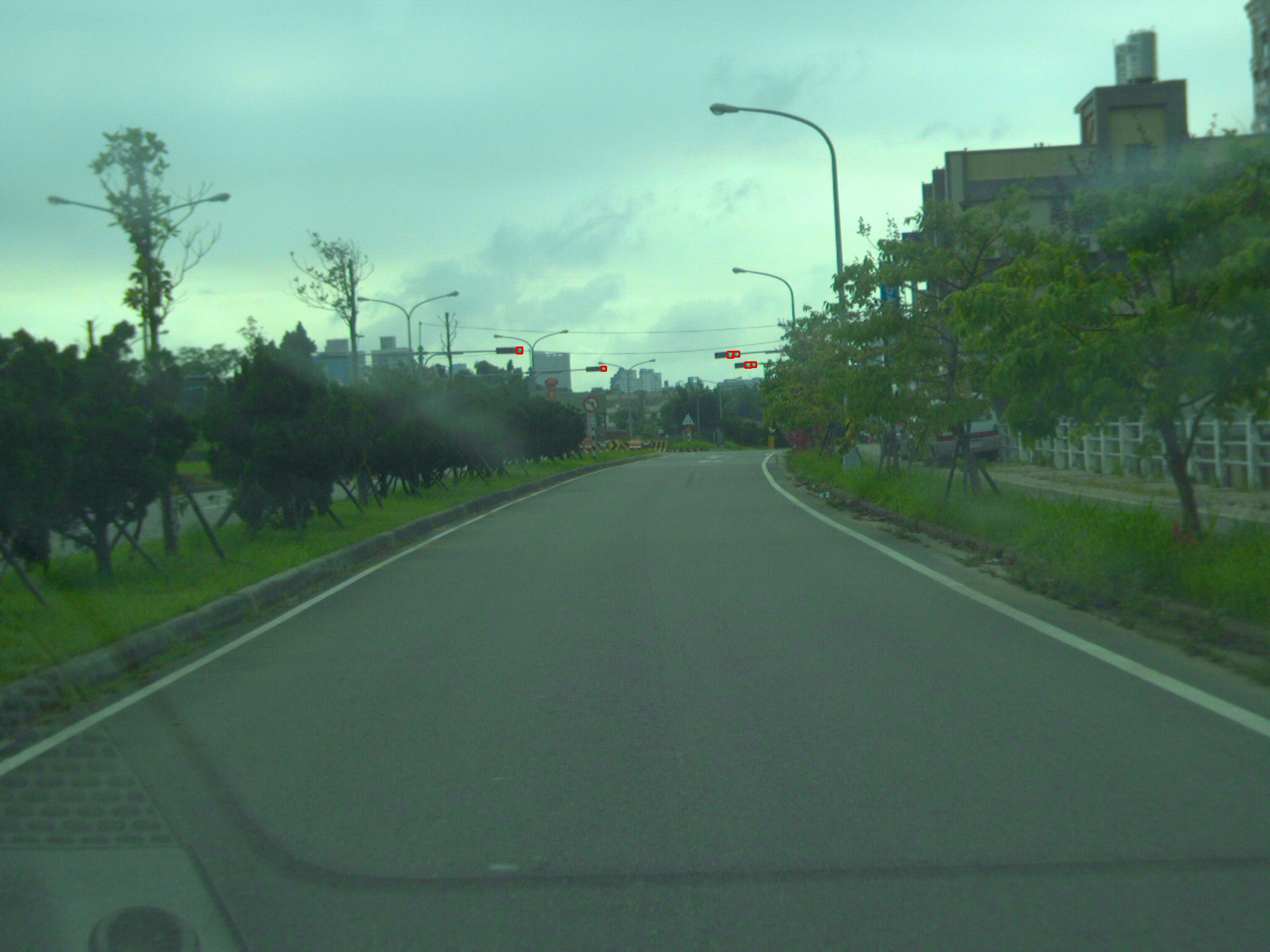}
  \caption{Detection results from the first stage of traffic light detection at various distances. In our implementation, 30\% of training data is used to generate new images for each augmentation set.}
  \label{fig:first_result}
\end{figure*}

After three rounds of data augmentation and network model training, Table~\ref{table:Ensembleresult} summarizes the miss rates of various models. The results demonstrate that ensemble learning with boosting effectively reduces the miss rate, as evidenced by model\_2 and model\_3. However, combining the outputs of two or three different models further improves performance, as shown in model\_(1$\cup$2) and model\_(1$\cup$2$\cup$3). These models leverage the strengths of individual models by combining their detection results.
It's important to note that data augmentation is performed by adjusting a percentage of training data using color characteristics derived from validation results. Specifically, augmented dataset \#1 consists of the original training set plus new sample images generated from the original training set based on color learning results obtained using the original network model. Augmented dataset \#2 is created by adding new samples generated from augmented dataset \#1 using color learning parameters derived from Model 1 on the validation set. This process can be repeated to generate a sequence of different models without relying on any testing data. In our implementation, 30\% of training data is used to generate new images for each augmentation set. Fig.~\ref{fig:first_result} presents the detection results from the first stage of traffic light detection at various distances.

\begin{table}[t]
  \centering
  \caption{The miss rates of various models after three rounds of data augmentation and network training.}
  \label{table:Ensembleresult}
  \small
  \setlength{\tabcolsep}{4pt}
  \begin{tabular}{lrrrr}
    \toprule
    Miss Rate & Red & Yellow & Green & All \\
    \midrule
    original                        & 13.69\% & 6.87\% & 3.24\% & 9.22\% \\
    model\_1                        & 7.31\%  & 6.56\% & 1.79\% & 5.17\% \\
    model\_2                        & 10.50\% & 5.56\% & 0.76\% & 6.44\% \\
    model\_3                        & 12.59\% & 6.40\% & 1.50\% & 7.93\% \\
    \midrule
    model\_(1$\cup$2)               & 5.58\%  & 4.32\% & 0.62\% & 3.61\% \\
    model\_(1$\cup$2$\cup$3)        & 4.11\%  & 4.09\% & 0.47\% & \textbf{2.74\%} \\
    \bottomrule
  \end{tabular}
\end{table}

\begin{figure}[t]
  \centering
  \includegraphics[width=.9\columnwidth]{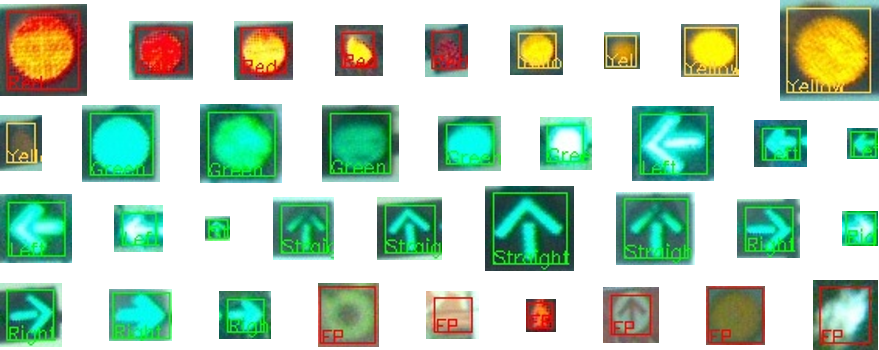}
  \caption{Traffic light state classification results obtained in the second stage. Some false positives include vehicle taillights, rearview mirrors, and pedestrian signal lights.}
  \label{fig:secondresult}
\end{figure}

\begin{figure}[t]
  \centering
  \includegraphics[width=.48\columnwidth]{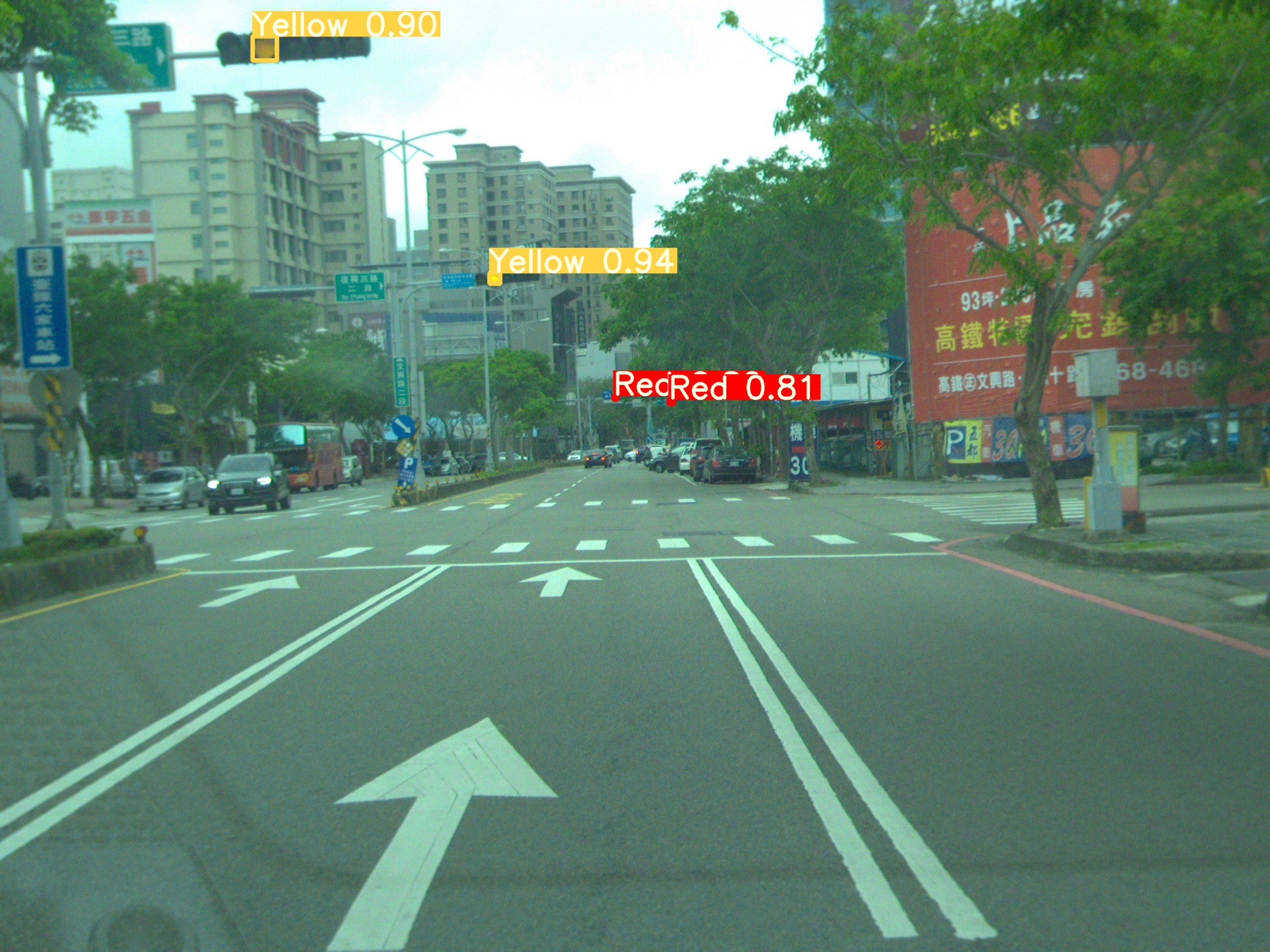}\hfill
  \includegraphics[width=.48\columnwidth]{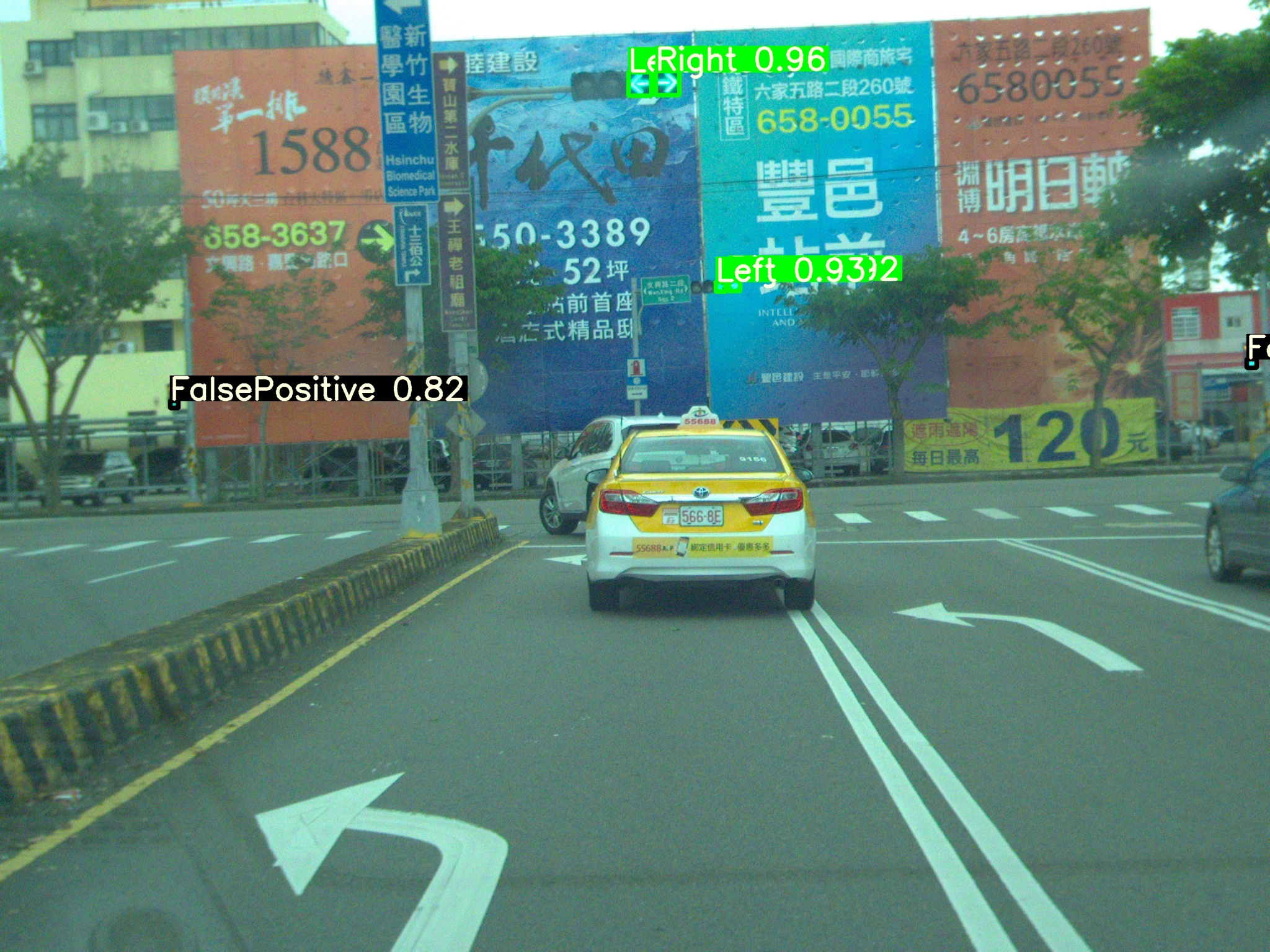}
  \caption{The final traffic light detection and recognition results.}
  \label{fig:result}
\end{figure}

Beyond YOLOv7, our proposed method was compared to plain YOLOv10, YOLOv9, YOLOv7, and Faster R-CNN.
As shown in Table~\ref{table:compare}, our data augmentation and ensemble learning approach improved the overall miss rate by 6.48\% compared to the original YOLOv7 and achieved the best miss rates for all traffic light colors.
In the second classification stage, we evaluated YOLOv10, YOLOv9, YOLOv7, AlexNet, ResNet, and VGG.
Table~\ref{table:twostageresultcompare} reveals that YOLOv10 outperformed the others, despite a slightly lower AP for left arrow lights.
False positives (FP) in the first stage, such as brake lights, signboard text, island reflectors, etc., can introduce diversity and potentially lower classification precision. YOLOv7, however, demonstrated the highest detection accuracy and was therefore chosen for our signal light classification network.
Fig.~\ref{fig:secondresult} presents some examples of traffic light state classification results.
The false positives include vehicle taillights, rearview mirrors, and pedestrian signal lights.
In summary, our proposed traffic light detection approach achieved a miss rate of 2.74\% and a recognition rate of 98.6\%. Fig.~\ref{fig:result} shows the final traffic light detection and recognition results.

In our two-stage network, the input image is resized to $640 \times 640$, and we adopt stochastic gradient descent (SGD) as the optimizer with learning rates of 0.001 and 0.0005, respectively. The model was trained with a batch size of 32 for 400 epochs, without using pretrained weights to train YOLOv7. The proposed algorithm was tested on Nvidia GeForce RTX 4090, achieving an average detection and recognition time of 0.084 seconds per image.

\begin{table}[t]
  \centering
  \caption{The performance comparison of various traffic light detection approaches in terms of the miss rate.}
  \label{table:compare}
  \small
  \setlength{\tabcolsep}{4pt}
  \begin{tabular}{lrrrr}
    \toprule
    Miss Rate & Red & Yellow & Green & All \\
    \midrule
    Faster R-CNN \cite{ren2015faster} & 53.70\% & 50.54\% & 45.40\% & 50.33\% \\
    YOLOv7 \cite{wang2022yolov7}      & 16.51\% & 46.38\% & 12.68\% & 25.13\% \\
    YOLOv9 \cite{wang2024yolov9}      & 34.92\% & 51.67\% & 38.23\% & 41.68\% \\
    YOLOv10 \cite{wang2024yolov10}    & 42.42\% & 57.98\% & 44.95\% & 48.45\% \\
    \midrule
    Our Method & \textbf{8.73\%} & \textbf{15.34\%} & \textbf{5.16\%} & \textbf{9.47\%} \\
    \bottomrule
  \end{tabular}
\end{table}

\begin{table*}[t]
  \centering
  \caption{The performance comparison of various traffic light detection techniques in the second classification stage (precision).}
  \label{table:twostageresultcompare}
  \small
  \begin{tabular}{lrrrrrrr}
    \toprule
    Precision & YOLOv10 & YOLOv9 & YOLOv7 & AlexNet & VGG16 & VGG19 & ResNet \\
    \midrule
    Red      & 99.5\% & 99.4\% & 98.9\% & 97.2\% & \textbf{99.9\%} & \textbf{99.9\%} & 99.6\% \\
    Yellow   & 99.5\% & 98.7\% & 98.6\% & 99.2\% & 98.8\% & \textbf{99.6\%} & \textbf{99.6\%} \\
    Green    & 98.9\% & 98.8\% & 97.7\% & 97.1\% & 99.3\% & \textbf{99.7\%} & 99.0\% \\
    Left     & 99.1\% & 99.0\% & 98.5\% & \textbf{100\%} & \textbf{100\%} & \textbf{100\%} & \textbf{100\%} \\
    Straight & 99.5\% & \textbf{99.9\%} & 99.1\% & 98.8\% & 99.4\% & 99.4\% & 99.6\% \\
    Right    & 99.5\% & \textbf{100\%} & 98.1\% & 98.9\% & 98.1\% & 99.2\% & 99.5\% \\
    FP       & \textbf{99.5\%} & 99.3\% & 99.4\% & 86.3\% & 83.8\% & 83.8\% & 92.4\% \\
    \midrule
    Average  & \textbf{99.4\%} & \textbf{99.4\%} & 98.6\% & 96.8\% & 97.1\% & 97.4\% & 98.5\% \\
    \bottomrule
  \end{tabular}
\end{table*}

\subsection{Ablation Study}

In the first stage,
we adopt the miss rate as the evaluation criterion instead of $1-$recall. Recall is defined as the ratio of correctly predicted samples to all ground truth samples, while $1-$recall represents the rate of position or state prediction errors. Since traffic light states are not classified in the first stage, we use the miss rate, which indicates the number of position-only errors, for evaluation. Table~\ref{table:missrate} presents the first stage detection results for red, yellow, and green lights using YOLOv7, including miss rate and $1-$recall. The results suggest that yellow lights are more prone to misclassification, and $1-$recall is not a suitable evaluation metric for this stage.

\begin{table}[t]
  \centering
  \caption{The comparison of the performance using $1-$recall and miss rate metrics to evaluate traffic light detection results.}
  \label{table:missrate}
  \small
  \setlength{\tabcolsep}{4pt}
  \begin{tabular}{lrrrr}
    \toprule
    & Red & Yellow & Green & All \\
    \midrule
    Miss Rate   & 13.69\% & 6.87\% & 3.24\% & 9.22\% \\
    $1-$Recall  & 13.70\% & 8.33\% & 3.24\% & 9.34\% \\
    \bottomrule
  \end{tabular}
\end{table}

In the first stage,
YOLOv7 predicts regions of interest (traffic light locations). While the network can simultaneously predict location and category, our focus is solely on detection, not classification. Therefore, the first stage detection network is trained with three classes (red, yellow, and green). As shown in Table~\ref{table:clscompare}, training with only three classes results in a significantly lower miss rate compared to training with six classes. This improvement can be attributed to the limited training samples for arrow lights, which negatively impacts the detection rate of green lights.

\begin{table*}[t]
  \centering
  \caption{The performance comparison (miss rate) of traffic light detection networks trained and tested using three classes (red, yellow, and green lights) and six classes (including arrow left, arrow straight, and arrow right).}
  \label{table:clscompare}
  \small
  \begin{tabular}{lrrrrrrr}
    \toprule
    & Red & Yellow & Green & Left & Straight & Right & All \\
    \midrule
    3 Classes & 13.69\% & 6.87\% & 3.24\%  & --      & --      & --      & 9.22\%  \\
    6 Classes & 11.53\% & 6.64\% & 12.50\% & 12.31\% & 27.52\% & 15.90\% & 13.97\% \\
    \bottomrule
  \end{tabular}
\end{table*}

\section{CONCLUSIONS}

Statistics indicate that hundreds of thousands of car accidents occur annually,
primarily due to human negligence. This paper introduces a traffic light detection and recognition method utilizing data augmentation and ensemble learning. Our two-stage approach initially identifies individual traffic light candidates with minimal false negatives. This is accomplished by learning color characteristics from the validation set to enhance data augmentation. An ensemble learning framework is then employed, training a sequence of network models on datasets with diverse color variations. The second stage eliminates false positives and classifies the six types of signal lights. Real-world scene image experiments have validated the effectiveness of our proposed approach, achieving a recognition rate of 98.6\%.
The future research will focus on reducing computational load and integrating the algorithm into hardware to achieve the real-time detection capability. The development of a complete driver warning system will be conducted by incorporating the detection of the number of signals, their sequence, and the corresponding lanes.

\balance
\bibliographystyle{IEEEtran}
\bibliography{references}

\begin{thebibliography}{10}
\providecommand{\url}[1]{#1}
\csname url@samestyle\endcsname
\providecommand{\newblock}{\relax}
\providecommand{\bibinfo}[2]{#2}
\providecommand{\BIBentrySTDinterwordspacing}{\spaceskip=0pt\relax}
\providecommand{\BIBentryALTinterwordstretchfactor}{4}
\providecommand{\BIBentryALTinterwordspacing}{\spaceskip=\fontdimen2\font plus
\BIBentryALTinterwordstretchfactor\fontdimen3\font minus
  \fontdimen4\font\relax}
\providecommand{\BIBforeignlanguage}[2]{{%
\expandafter\ifx\csname l@#1\endcsname\relax
\typeout{** WARNING: IEEEtran.bst: No hyphenation pattern has been}%
\typeout{** loaded for the language `#1'. Using the pattern for}%
\typeout{** the default language instead.}%
\else
\language=\csname l@#1\endcsname
\fi
#2}}
\providecommand{\BIBdecl}{\relax}
\BIBdecl

\bibitem{ma2023collision}
Y.~Ma, Q.~Liu, J.~Fu, K.~Liufu, and Q.~Li, ``Collision-avoidance lane change
  control method for enhancing safety for connected vehicle platoon in mixed
  traffic environment,'' \emph{Accident Analysis \& Prevention}, vol. 184, p.
  106999, 2023.

\bibitem{liufu2021multiobjective}
K.~Liufu, Q.~Liu, Y.~Lu, Z.~Chen, Z.~Zhang, and Q.~Li, ``Multiobjective
  optimization on cooperative control of autonomous emergency steering and
  occupant restraint system for enhancing occupant safety,'' \emph{Accident
  Analysis \& Prevention}, vol. 159, p. 106302, 2021.

\bibitem{borrego2020resource}
J.~Borrego-Carazo, D.~Castells-Rufas, E.~Biempica, and J.~Carrabina,
  ``Resource-constrained machine learning for adas: A systematic review,''
  \emph{IEEE Access}, vol.~8, pp. 40\,573--40\,598, 2020.

\bibitem{gautam2023image}
S.~Gautam and A.~Kumar, ``Image-based automatic traffic lights detection system
  for autonomous cars: a review,'' \emph{Multimedia Tools and Applications},
  pp. 1--48, 2023.

\bibitem{megalingam2023indian}
R.~K. Megalingam, K.~Thanigundala, S.~R. Musani, H.~Nidamanuru, and L.~Gadde,
  ``Indian traffic sign detection and recognition using deep learning,''
  \emph{International journal of transportation science and technology},
  vol.~12, no.~3, pp. 683--699, 2023.

\bibitem{balasubramani2024fuzzy}
K.~Balasubramani and U.~M. Natarajan, ``A fuzzy wavelet neural network (fwnn)
  and hybrid optimization machine learning technique for traffic flow
  prediction,'' \emph{Babylonian Journal of Machine Learning}, vol. 2024, pp.
  121--132, 2024.

\bibitem{jensen2016vision}
M.~B. Jensen, M.~P. Philipsen, A.~M{\o}gelmose, T.~B. Moeslund, and M.~M.
  Trivedi, ``Vision for looking at traffic lights: Issues, survey, and
  perspectives,'' \emph{IEEE transactions on intelligent transportation
  systems}, vol.~17, no.~7, pp. 1800--1815, 2016.

\bibitem{yeh2021traffic}
T.-W. Yeh, H.-Y. Lin, and C.-C. Chang, ``Traffic light and arrow signal
  recognition based on a unified network,'' \emph{Applied Sciences}, vol.~11,
  no.~17, p. 8066, 2021.

\bibitem{wang2022yolov7}
C.-Y. Wang, A.~Bochkovskiy, and H.-Y.~M. Liao, ``{YOLOv7}: Trainable
  bag-of-freebies sets new state-of-the-art for real-time object detectors,''
  \emph{arXiv preprint arXiv:2207.02696}, 2022.

\bibitem{ren2015faster}
S.~Ren, K.~He, R.~Girshick, and J.~Sun, ``Faster r-cnn: Towards real-time
  object detection with region proposal networks,'' \emph{Advances in neural
  information processing systems}, vol.~28, 2015.

\bibitem{yao2024coarse}
Z.~Yao, Q.~Liu, J.~Fu, Q.~Xie, B.~Li, Q.~Ye, and Q.~Li, ``A coarse-to-fine deep
  learning based framework for traffic light recognition,'' \emph{IEEE
  Transactions on Intelligent Transportation Systems}, 2024.

\bibitem{chen2024traffic}
Y.-C. Chen and H.-Y. Lin, ``Traffic light detection and recognition using
  ensemble learning with color-based data augmentation,'' in \emph{2024 IEEE
  Intelligent Vehicles Symposium (IV)}.\hskip 1em plus 0.5em minus 0.4em\relax
  IEEE, 2024, pp. 3199--3204.

\bibitem{lin2021two}
S.-Y. Lin and H.-Y. Lin, ``A two-stage framework for diverse traffic light
  recognition based on individual signal detection,'' in \emph{Mediterranean
  Conference on Pattern Recognition and Artificial Intelligence}.\hskip 1em
  plus 0.5em minus 0.4em\relax Springer, 2021, pp. 265--278.

\bibitem{krizhevsky2017imagenet}
A.~Krizhevsky, I.~Sutskever, and G.~E. Hinton, ``Imagenet classification with
  deep convolutional neural networks,'' vol.~60, no.~6.\hskip 1em plus 0.5em
  minus 0.4em\relax AcM New York, NY, USA, 2017, pp. 84--90.

\bibitem{girshick2014rich}
R.~Girshick, J.~Donahue, T.~Darrell, and J.~Malik, ``Rich feature hierarchies
  for accurate object detection and semantic segmentation,'' in
  \emph{Proceedings of the IEEE conference on computer vision and pattern
  recognition}, 2014, pp. 580--587.

\bibitem{girshick2015fast}
R.~Girshick, ``Fast r-cnn,'' in \emph{Proceedings of the IEEE international
  conference on computer vision}, 2015, pp. 1440--1448.

\bibitem{redmon2016you}
J.~Redmon, S.~Divvala, R.~Girshick, and A.~Farhadi, ``You only look once:
  Unified, real-time object detection,'' in \emph{Proceedings of the IEEE
  conference on computer vision and pattern recognition}, 2016, pp. 779--788.

\bibitem{redmon2017yolo9000}
J.~Redmon and A.~Farhadi, ``Yolo9000: better, faster, stronger,'' in
  \emph{Proceedings of the IEEE conference on computer vision and pattern
  recognition}, 2017, pp. 7263--7271.

\bibitem{Jocher_YOLOv5_by_Ultralytics_2020}
\BIBentryALTinterwordspacing
G.~Jocher, ``{YOLOv5} by {Ultralytics},'' May 2020, version 7.0, doi:
  10.5281/zenodo.3908559. [Online]. Available:
  \url{https://github.com/ultralytics/yolov5}
\BIBentrySTDinterwordspacing

\bibitem{liu2016ssd}
W.~Liu, D.~Anguelov, D.~Erhan, C.~Szegedy, S.~Reed, C.-Y. Fu, and A.~C. Berg,
  ``Ssd: Single shot multibox detector,'' in \emph{Computer Vision--ECCV 2016:
  14th European Conference, Amsterdam, The Netherlands, October 11--14, 2016,
  Proceedings, Part I 14}.\hskip 1em plus 0.5em minus 0.4em\relax Springer,
  2016, pp. 21--37.

\bibitem{vaswani2017attention}
A.~Vaswani, N.~Shazeer, N.~Parmar, J.~Uszkoreit, L.~Jones, A.~N. Gomez,
  {\L}.~Kaiser, and I.~Polosukhin, ``Attention is all you need,''
  \emph{Advances in neural information processing systems}, vol.~30, 2017.

\bibitem{han2022survey}
K.~Han, Y.~Wang, H.~Chen, X.~Chen, J.~Guo, Z.~Liu, Y.~Tang, A.~Xiao, C.~Xu,
  Y.~Xu \emph{et~al.}, ``A survey on vision transformer,'' \emph{IEEE
  transactions on pattern analysis and machine intelligence}, vol.~45, no.~1,
  pp. 87--110, 2022.

\bibitem{carion2020end}
N.~Carion, F.~Massa, G.~Synnaeve, N.~Usunier, A.~Kirillov, and S.~Zagoruyko,
  ``End-to-end object detection with transformers,'' in \emph{European
  conference on computer vision}.\hskip 1em plus 0.5em minus 0.4em\relax
  Springer, 2020, pp. 213--229.

\bibitem{liu2022video}
Z.~Liu, J.~Ning, Y.~Cao, Y.~Wei, Z.~Zhang, S.~Lin, and H.~Hu, ``Video swin
  transformer,'' in \emph{Proceedings of the IEEE/CVF conference on computer
  vision and pattern recognition}, 2022, pp. 3202--3211.

\bibitem{omachi2010detection}
M.~Omachi and S.~Omachi, ``Detection of traffic light using structural
  information,'' in \emph{IEEE 10th international conference on signal
  processing proceedings}.\hskip 1em plus 0.5em minus 0.4em\relax IEEE, 2010,
  pp. 809--812.

\bibitem{gomez2014traffic}
A.~E. Gomez, F.~A. Alencar, P.~V. Prado, F.~S. Osorio, and D.~F. Wolf,
  ``Traffic lights detection and state estimation using hidden markov models,''
  in \emph{2014 IEEE intelligent vehicles symposium proceedings}.\hskip 1em
  plus 0.5em minus 0.4em\relax IEEE, 2014, pp. 750--755.

\bibitem{john2014traffic}
V.~John, K.~Yoneda, B.~Qi, Z.~Liu, and S.~Mita, ``Traffic light recognition in
  varying illumination using deep learning and saliency map,'' in \emph{17th
  International IEEE Conference on Intelligent Transportation Systems
  (ITSC)}.\hskip 1em plus 0.5em minus 0.4em\relax IEEE, 2014, pp. 2286--2291.

\bibitem{ozcelik2017vision}
Z.~Ozcelik, C.~Tastimur, M.~Karakose, and E.~Akin, ``A vision based traffic
  light detection and recognition approach for intelligent vehicles,'' in
  \emph{2017 International Conference on Computer Science and Engineering
  (UBMK)}.\hskip 1em plus 0.5em minus 0.4em\relax IEEE, 2017, pp. 424--429.

\bibitem{weber2016deeptlr}
M.~Weber, P.~Wolf, and J.~M. Z{\"o}llner, ``Deeptlr: A single deep
  convolutional network for detection and classification of traffic lights,''
  in \emph{2016 IEEE intelligent vehicles symposium (IV)}.\hskip 1em plus 0.5em
  minus 0.4em\relax IEEE, 2016, pp. 342--348.

\bibitem{sermanet2013overfeat}
P.~Sermanet, D.~Eigen, X.~Zhang, M.~Mathieu, R.~Fergus, and Y.~LeCun,
  ``Overfeat: Integrated recognition, localization and detection using
  convolutional networks,'' \emph{arXiv preprint arXiv:1312.6229}, 2013.

\bibitem{jensen2017evaluating}
M.~B. Jensen, K.~Nasrollahi, and T.~B. Moeslund, ``Evaluating state-of-the-art
  object detector on challenging traffic light data,'' in \emph{Proceedings of
  the IEEE Conference on Computer Vision and Pattern Recognition Workshops},
  2017, pp. 9--15.

\bibitem{muller2018detecting}
J.~M{\"u}ller and K.~Dietmayer, ``Detecting traffic lights by single shot
  detection,'' in \emph{2018 21st International Conference on Intelligent
  Transportation Systems (ITSC)}.\hskip 1em plus 0.5em minus 0.4em\relax IEEE,
  2018, pp. 266--273.

\bibitem{szegedy2016rethinking}
C.~Szegedy, V.~Vanhoucke, S.~Ioffe, J.~Shlens, and Z.~Wojna, ``Rethinking the
  inception architecture for computer vision,'' in \emph{Proceedings of the
  IEEE conference on computer vision and pattern recognition}, 2016, pp.
  2818--2826.

\bibitem{aneesh2019real}
A.~Aneesh, L.~Shine, R.~Pradeep, and V.~Sajith, ``Real-time traffic light
  detection and recognition based on deep retinanet for self driving cars,'' in
  \emph{2019 2nd International Conference on Intelligent Computing,
  Instrumentation and Control Technologies (ICICICT)}, vol.~1.\hskip 1em plus
  0.5em minus 0.4em\relax IEEE, 2019, pp. 1554--1557.

\bibitem{ou2022traffic}
Y.~Ou, Y.~Sun, X.~Yu, and L.~Yun, ``Traffic signal light recognition based on
  transformer,'' in \emph{International Conference on Computer Engineering and
  Networks}.\hskip 1em plus 0.5em minus 0.4em\relax Springer, 2022, pp.
  1354--1361.

\bibitem{cai2012real}
Z.~Cai, Y.~Li, and M.~Gu, ``Real-time recognition system of traffic light in
  urban environment,'' in \emph{2012 IEEE Symposium on Computational
  Intelligence for Security and Defence Applications}.\hskip 1em plus 0.5em
  minus 0.4em\relax IEEE, 2012, pp. 1--6.

\bibitem{widyantoro2017circle}
D.~H. Widyantoro \emph{et~al.}, ``Circle and arrow traffic light recognition,''
  in \emph{2017 IEEE International Conference on Cybernetics and Computational
  Intelligence (CyberneticsCom)}.\hskip 1em plus 0.5em minus 0.4em\relax IEEE,
  2017, pp. 34--38.

\bibitem{chen2016accurate}
Z.~Chen and X.~Huang, ``Accurate and reliable detection of traffic lights using
  multiclass learning and multiobject tracking,'' \emph{IEEE Intelligent
  Transportation Systems Magazine}, vol.~8, no.~4, pp. 28--42, 2016.

\bibitem{weber2018hdtlr}
M.~Weber, M.~Huber, and J.~M. Z{\"o}llner, ``Hdtlr: A cnn based hierarchical
  detector for traffic lights,'' in \emph{2018 21st International Conference on
  Intelligent Transportation Systems (ITSC)}.\hskip 1em plus 0.5em minus
  0.4em\relax IEEE, 2018, pp. 255--260.

\bibitem{kim2018deep}
J.~Kim, H.~Cho, M.~Hwangbo, J.~Choi, J.~Canny, and Y.~P. Kwon, ``Deep traffic
  light detection for self-driving cars from a large-scale dataset,'' in
  \emph{2018 21st International Conference on Intelligent Transportation
  Systems (ITSC)}.\hskip 1em plus 0.5em minus 0.4em\relax IEEE, 2018, pp.
  280--285.

\bibitem{wang2023lightweight}
X.~Wang, J.~Han, H.~Xiang, B.~Wang, G.~Wang, H.~Shi, L.~Chen, and Q.~Wang, ``A
  lightweight traffic lights detection and recognition method for mobile
  platform,'' \emph{Drones}, vol.~7, no.~5, p. 293, 2023.

\bibitem{yao2023tl}
Z.~Yao, Q.~Liu, Q.~Xie, and Q.~Li, ``Tl-detector: Lightweight based real-time
  traffic light detection model for intelligent vehicles,'' \emph{IEEE
  Transactions on Intelligent Transportation Systems}, vol.~24, no.~9, pp.
  9736--9750, 2023.

\bibitem{dietterich2002ensemble}
T.~G. Dietterich \emph{et~al.}, ``Ensemble learning,'' \emph{The handbook of
  brain theory and neural networks}, vol.~2, no.~1, pp. 110--125, 2002.

\bibitem{philipsen2015traffic}
M.~P. Philipsen, M.~B. Jensen, A.~M{\o}gelmose, T.~B. Moeslund, and M.~M.
  Trivedi, ``Traffic light detection: A learning algorithm and evaluations on
  challenging dataset,'' in \emph{2015 IEEE 18th International Conference on
  Intelligent Transportation Systems}.\hskip 1em plus 0.5em minus 0.4em\relax
  IEEE, 2015, pp. 2341--2345.

\bibitem{behrendt2017deep}
K.~Behrendt, L.~Novak, and R.~Botros, ``A deep learning approach to traffic
  lights: Detection, tracking, and classification,'' in \emph{2017 IEEE
  International Conference on Robotics and Automation (ICRA)}.\hskip 1em plus
  0.5em minus 0.4em\relax IEEE, 2017, pp. 1370--1377.

\bibitem{fregin2017feature}
A.~Fregin, J.~M{\"u}ller, and K.~Dietmayer, ``Feature detectors for traffic
  light recognition,'' in \emph{2017 IEEE 20th International Conference on
  Intelligent Transportation Systems (ITSC)}.\hskip 1em plus 0.5em minus
  0.4em\relax IEEE, 2017, pp. 339--346.

\bibitem{wang2024yolov9}
C.-Y. Wang, I.-H. Yeh, and H.-Y.~M. Liao, ``Yolov9: Learning what you want to
  learn using programmable gradient information,'' \emph{arXiv preprint
  arXiv:2402.13616}, 2024.

\bibitem{wang2024yolov10}
A.~Wang, H.~Chen, L.~Liu, K.~Chen, Z.~Lin, J.~Han, and G.~Ding, ``Yolov10:
  Real-time end-to-end object detection,'' \emph{arXiv preprint
  arXiv:2405.14458}, 2024.

\end{thebibliography}

\end{document}